\documentclass[12pt]{article} %
\usepackage[sectionbib]{natbib}
\usepackage{titlesec,secdot}
\usepackage{array,epsfig,fancyhdr,rotating}
\usepackage[hidelinks]{hyperref}
\hypersetup{pdftitle={Transfer Learning for Robust Functional Linear Regression},
  pdfauthor={Jiaya Wu, Shan Luo, Jin-Ting Zhang}}
\titleformat{\section}
  {\normalfont\bfseries\fontsize{12}{14pt plus.8pt minus .6pt}\selectfont}
  {\thesection}{1em}{}
\renewcommand{\theequation}{\thesection\arabic{equation}}
\titleformat{\subsection}
  {\normalfont\bfseries\fontsize{12}{14pt plus.8pt minus .6pt}\selectfont}
  {\thesubsection}{1em}{}

\usepackage[pass]{geometry}

\usepackage{amsmath}
\usepackage{amssymb}
\usepackage{amsfonts}
\usepackage{multirow}
\usepackage{amsthm}
\usepackage{booktabs}
\newtheorem{theorem}{Theorem}
\newtheorem{lemma}{Lemma}

\newtheorem{proposition}{Proposition}
\theoremstyle{definition}

\newtheorem{assumption}{Assumption}

\newtheorem{assumptionp}{Assumption}

\newtheorem{remark}{Remark}
\usepackage[font=small]{caption}
\DeclareCaptionLabelFormat{realcontinued}{#1~#2\space(continued)}
\usepackage{algorithm} 
\usepackage{algpseudocode}

\usepackage{xcolor} 
\colorlet{revisionred}{black}
\colorlet{methodcontext}{black}
\makeatletter
\newcommand{\methodnormalcolor}{%
  \extractcolorspec{.}\method@current
  \extractcolorspec{red}\method@red
  \extractcolorspec{revisionred}\method@revisionred
  \ifx\method@current\method@red
    \color{methodcontext}%
  \else
    \ifx\method@current\method@revisionred\color{methodcontext}\fi
  \fi}
\makeatother
\DeclareRobustCommand{\methodrev}[1]{%
  \begingroup
  \methodnormalcolor\colorlet{methodcontext}{.}%
  \textcolor{revisionred}{#1}%
  \endgroup}
\DeclareRobustCommand{\methodname}[1]{{\texttt{#1}}}
\DeclareRobustCommand{\RIWname}[1]{\ensuremath{{\texttt{RIW}_{\texttt{#1}}}}}
\DeclareRobustCommand{\ORIWname}[1]{\ensuremath{{\texttt{ORIW}_{\texttt{#1}}}}}
\DeclareRobustCommand{\RRIWname}[1]{\ensuremath{{\texttt{RRIW}_{\texttt{#1}}}}}
\DeclareMathOperator*{\argmin}{argmin}

\newcommand{\vc}{\mbox{\boldmath $c$}}

\newcommand{\tr}{\mbox{ $tr$}}

\newcommand{\Rmnum}[1]{\uppercase\expandafter{\romannumeral #1}}

\usepackage{amsmath,amssymb,amsfonts,booktabs,array,graphicx,makecell,longtable}
\usepackage{pdflscape,xcolor,lmodern,microtype,float,secdot}
\usepackage{afterpage}
\makeatletter
\newcommand{\restorebodyoutputheight}{%
  \global\@colht=\textheight
  \global\@colroom=\textheight
  \global\vsize=\textheight}
\makeatother

\newcommand{\bestestinline}[1]{\textbf{#1}}
\newcommand{\bestoracleinline}[1]{\textbf{\textit{#1}}}

\newcommand{\NAcell}{\textemdash}

\definecolor{bestblue}{RGB}{0,78,166}
\colorlet{bestred}{red}

\DeclareCaptionFont{simcaption}{\fontsize{10.95}{13.6}\selectfont}
\newcommand{\simresult}[2]{#1}
\newlength{\bodyfooterposition}
\AtBeginDocument{\setlength{\bodyfooterposition}{\dimexpr
  \topmargin+\headheight+\headsep+\textheight+\footskip\relax}}
\fancypagestyle{simulationtable}{%
  \fancyhf{}%
  \setlength{\headwidth}{\textwidth}%
  \fancyfoot[C]{\fontsize{9}{10}\selectfont\raisebox{\dimexpr
    \topmargin+\headheight+\headsep+\textheight+\footskip
    -\bodyfooterposition\relax}[0pt][0pt]{\thepage}}%
  \renewcommand{\headrulewidth}{0.4pt}%
  \renewcommand{\footrulewidth}{0pt}}
\newenvironment{simulationtablepage}{%
  \thispagestyle{simulationtable}%
  \begingroup
  \renewcommand{\baselinestretch}{1}\fontsize{12}{14.5}\selectfont
  \setlength{\intextsep}{0pt}%
  \color{black}%
}{%
  \par\endgroup
  \clearpage
}

\DeclareCaptionFont{realcaption}{\fontsize{10.5}{12.6}\selectfont}
\newcommand{\realabscell}[4]{%
  \raisebox{-.42\height}{\shortstack[c]{#1\\[-2pt]%
    {\mdseries\upshape\color[gray]{0.38}\fontsize{6.5}{6.5}\selectfont #2}\\[-1.5pt]%
    #3\\[-2pt]%
    {\mdseries\upshape\color[gray]{0.38}\fontsize{6.5}{6.5}\selectfont #4}}}}
\newcommand{\realcicell}[2]{\shortstack[c]{#1\\[-1pt]%
  {\color[gray]{0.38}\fontsize{8}{9}\selectfont #2}}}

\begin{document}

\renewcommand{\baselinestretch}{2}

\markboth{\hfill{\footnotesize\rm Jiaya Wu AND Shan Luo AND Jin-ting Zhang} \hfill}
{\hfill {\footnotesize\rm Transfer Learning for Robust Functional Linear Regression} \hfill}

\renewcommand{\thefootnote}{\fnsymbol{footnote}}
$\ $\par

\fontsize{12}{14pt plus.8pt minus .6pt}\selectfont \vspace{0.8pc}
\centerline{\large\bf Transfer Learning for Robust Functional Linear Regression}
\vspace{.4cm} 
\centerline{Jiaya Wu\footnotemark[1], Shan Luo\footnotemark[2], Jin-Ting Zhang\footnotemark[3]}
\begingroup
\makeatletter
\long\def\@makefntext#1{%
  \noindent\hb@xt@1.8em{\hss\@makefnmark}%
  \parbox[t]{\dimexpr\linewidth-1.8em\relax}{#1}}
\makeatother
\footnotetext[1]{\renewcommand{\baselinestretch}{1}\fontsize{9}{11}\selectfont\raggedright
School of Mathematical Sciences, Shanghai Jiao Tong University.\\
E-mail: \href{mailto:wujiaya23@sjtu.edu.cn}{\mbox{wujiaya23@sjtu.edu.cn}}}
\footnotetext[2]{\renewcommand{\baselinestretch}{1}\fontsize{9}{11}\selectfont\raggedright
School of Mathematical Sciences, Shanghai Jiao Tong University.\\
E-mail: \href{mailto:sluomath@sjtu.edu.cn}{\mbox{sluomath@sjtu.edu.cn}}}
\footnotetext[3]{\renewcommand{\baselinestretch}{1}\fontsize{9}{11}\selectfont\raggedright
Department of Statistics and Data Science, Zhejiang Gongshang University, China.\\
E-mail: \href{mailto:stazjt@nus.edu.sg}{\mbox{stazjt@nus.edu.sg}}}
\endgroup
 \vspace{.55cm} \fontsize{9}{11.5pt plus.8pt minus.6pt}\selectfont

\begin{quotation}
\noindent {\it Abstract:}
This paper introduces a novel transfer learning framework for robust functional linear regression (FLR) to address challenges posed by outliers, heavy-tailed noise, and small sample sizes in functional data analysis (FDA). Traditional FLR methods, which rely on least-squares estimation, often yield biased or inefficient estimates when model assumptions are violated. To enhance robustness, we integrate adaptive Huber regression with transfer learning, leveraging related source datasets to improve target model estimation. Our approach circumvents the curse of dimensionality by focusing on one-dimensional density estimation for importance weighting. Theoretical and empirical analyses demonstrate the favorable performance of our method in prediction accuracy and robustness across symmetric, asymmetric, and heavy-tailed error distributions.

\vspace{9pt}
\end{quotation}\par

\def\thefigure{\arabic{figure}}
\def\thetable{\arabic{table}}

\renewcommand{\theequation}{\thesection.\arabic{equation}}

\fontsize{12}{14pt plus.8pt minus .6pt}\selectfont

\section{Introduction}

Recent advances in automated data collection have led to the proliferation of functional datasets in fields like economics, finance, and health sciences. This has established Functional Data Analysis (FDA) as a major research area, with foundational texts by \cite{Ramsay2005, Ferraty2006,zhang2013, Hsing2015, Kokoszka2017}. A key tool in FDA, Functional Linear Regression (FLR), has evolved from classical methods based on Functional Principal Component Analysis (e.g., \citealt{Cai2006,Hall2007,Yao2005,Yuan2010}) to a more theoretical reproducing kernel Hilbert space (RKHS) framework. \cite{Yuan2010} and \cite{cai2012Minimax} notably reformulated FLR within this framework, establishing minimax optimal and adaptive risk rates. However, a significant limitation of these methods is their lack of robustness, as their reliance on least squares makes them highly susceptible to outliers and heavy-tailed noise, often leading to biased estimates in real-world applications.

To address the lack of robustness in FLR, several robust techniques have been developed. The Huber loss (\citealt{Huber1964}) provides a balanced alternative to least squares by mitigating the influence of outliers. Subsequent work by \cite{Huber1981}, \cite{Rousseeuw2005}, and \cite{Maronna2006} further refined these methods. A key advancement is the adaptive Huber loss (\citealt{Sun2020}), which employs a diverging robustness parameter $\theta$ to enable consistent estimation under only a finite $(1+p)$-th moment ($p > 0$) of the noise. This estimator achieves efficiency comparable to least squares when $p \geq 1$, making it suitable for asymmetric or heterogeneous errors. This framework was recently extended to FLR by \cite{peng2024functional}.

Despite progress, FLR models remain challenged by small sample sizes, which inherently limit estimator performance. Transfer learning offers a solution by leveraging related source datasets to improve target models. However, its application to FLR is underdeveloped. Existing FPCA-based methods (\citealt{hu2025transfer, jiao2025coefficient}) focus on slope estimation, while \cite{lin2024hypothesis} analyze prediction risk. These approaches require explicit source selection and are sensitive to misspecification and heavy-tailed errors.

{\color{black} In this paper,\label{intro:riw-discussion-start} we introduce a novel importance-weighted transfer learning framework for robust
functional linear regression (FLR). The central idea of our approach is to
perform transfer at the observation level: source observations are screened
and reweighted according to their residual compatibility with the target
task, so that useful information can be extracted even from a source domain
that is not globally similar to the target, without requiring explicit
source selection.

Our methodology is motivated by and closely related to the residual
importance-weighting framework of \citet{zhao2023residual}, but extends this
principle from finite-dimensional linear regression to functional linear
regression. More specifically, the construction of our \methodname{RIW}
procedure follows the same basic residual-compatibility principle: source
observations are first evaluated through their residuals relative to the
corresponding regression model, and source observations that are more
compatible with the target domain are subsequently selected and reweighted
through a residual density ratio.

The main challenge in this extension therefore lies in establishing
excess-risk bounds in the infinite-dimensional setting of functional
linear regression.
In particular, the finite-dimensional
covariance matrices, regression coefficients, and regularization terms in
\citet{zhao2023residual} must be replaced by covariance operators, coefficient
functions, and RKHS/operator-based regularization. This requires developing
conditions and convergence arguments involving the eigenstructure and
compatibility of the functional covariance operators. In addition, the
analysis must control the effects of estimating infinite-dimensional
regression functions and of selecting and weighting functional observations.

Within this RKHS and operator-theoretic framework, we develop both oracle
and estimated procedures based on observation-level screening and weighting.
For the estimated procedure,
our theory explicitly characterizes the additional estimation costs
associated with residual density estimation, screening, and importance-weight
estimation. We establish excess-risk and prediction results for both
quadratic and Huber losses. To accommodate heavy-tailed errors, we
incorporate the Huber loss into the residual importance-weighting framework,
drawing on the robust functional linear regression analysis of
\citet{peng2024functional}. Under the stated assumptions, the resulting
Huber-loss theory allows errors with finite $(1+p)$th moments for
$p\in(0,1]$. Under the conditions specified in our theoretical results, the
estimated procedure also provides protection against negative transfer, and
in source-rich regimes it can attain an excess-risk rate strictly smaller
in order than the corresponding target-only benchmark and the rate
considered in \citet{lin2024hypothesis}. Our analysis further reveals a phase
transition from the heavy-tailed Huber regime to the finite-variance
quadratic regime under the corresponding moment and smoothness conditions.

Thus, we emphasize that the residual importance-weighting principle itself is inherited from
\citet{zhao2023residual}; the methodological and theoretical contribution of
the present work is its extension to infinite-dimensional functional linear
regression within an RKHS and covariance-operator framework. This includes observation-level
transfer, robust estimation under heavy-tailed errors, and excess-risk bounds
for oracle and estimated procedures under quadratic and Huber losses, with
nuisance-estimation effects quantified for the latter. Finally, residual
density estimation remains one-dimensional, avoiding high-dimensional
density-ratio estimation, while implementation reduces to a finite-dimensional
problem on the observed functional grid.\label{intro:riw-discussion-end}
}

 The remainder of this paper is organized as follows: Section \ref{methodology} introduces our proposed method and addresses the computational issues. Our theoretical results are presented in Section \ref{theoretical}. Extensive numerical study results are given in Section \ref{simulation}, and a real data application is discussed in Section \ref{realdata}.

\section{Transfer Learning for Robust FLR}
\label{methodology}

Let $\mathcal{L}^2(\mathcal{T})$ be the space of square-integrable functions on $\mathcal{T}$, equipped with the inner product $\langle f_1, f_2\rangle_2 = \int_{\mathcal{T}} f_1(t)f_2(t)dt$ and norm $\|f\|_2 = \sqrt{\langle f, f\rangle_2}$. 
Let $[m]$ denote the set $\{1,\ldots,m\}$ for a positive integer $m$. 

We consider a scalar-on-function FLR model across multiple tasks:
\begin{equation}
\label{modelspecif}
y_{i\ell} = a_{\ell} + \langle X_{i\ell}, \beta_{\ell} \rangle_{2} + \epsilon_{i\ell},\;\;i \in [n_{\ell}],\;\;\ell \in \{0\} \cup [\kappa],
\end{equation}
where $\ell=0$ denotes the target task and $\ell\in [\kappa]$ indexes the source tasks. Here, $X_{i\ell} \in \mathcal{L}^2(\mathcal{T})$ are functional predictors, $y_{i\ell} \in \mathbb{R}$ are scalar responses, and $\epsilon_{i\ell}$ are random errors. Denote $Z_{i\ell}=(X_{i\ell},y_{i\ell})$. The observations $\mathcal{D}_{\ell}=\{Z_{i\ell}\}_{i\in [n_{\ell}]}$ are drawn from population distribution $\mathbb{P}_{\ell}$. 
We assume $n_0 \ll \sum_{\ell=1}^{\kappa}n_{\ell}$, consistent with typical transfer learning scenarios where target data is scarce relative to source data. We assume the slope function $\beta_0$ belongs to an RKHS $\mathcal{H}(K) \subset \mathcal{L}^2(\mathcal{T})$ with reproducing kernel $K$.

Let $C(s,t)$ be the covariance function of $X$, and $\mathcal{L}_R: \mathcal{L}^2(\mathcal{T}) \rightarrow \mathcal{L}^2(\mathcal{T})$ denote the integral operator with kernel $R$, defined by $\mathcal{L}_R(g) = \int_{\mathcal{T}} R(\cdot,s)g(s)ds$. By the spectral theorem, $R(s,t) = \sum_{\ell \geq 1} \gamma_{\ell}^R \phi_{\ell}^R(s)\phi_{\ell}^R(t)$, where ${(\gamma_{\ell}^R, \phi_{\ell}^R)}$ are eigenvalue-eigenfunction pairs of $\mathcal{L}_R$ with $\gamma_1^R \geq \gamma_2^R \geq \cdots \geq 0$. The operator $\mathcal{L}_{R^{1/2}}$ satisfies $\mathcal{L}_{R^{1/2}}(\phi_{\ell}^R) = \sqrt{\gamma_{\ell}^R}\phi_{\ell}^R$. For a given reproducing kernel $ K $ and a covariance function $ C $, define the linear operator $ \mathcal{L}_{K^{1/2}CK^{1/2}} $ by  
$\mathcal{L}_{K^{1/2}CK^{1/2}} = \mathcal{L}_{K^{1/2}} \circ \mathcal{L}_C \circ \mathcal{L}_{K^{1/2}},$ where $\circ$ denotes the composition of linear operators, that is,
$
\mathcal{L}_{K^{1 / 2} C K^{1 / 2}}(g)=\mathcal{L}_{K^{1 / 2}}\left[\mathcal{L}_C\left\{\mathcal{L}_{K^{1 / 2}}(g)\right\}\right].
$ For any $\beta \in \mathcal{H}(K)$, there exists $g \in \mathcal{L}^2(\mathcal{T})$ such that $\beta = \mathcal{L}_{K^{1/2}}(g)$. In what follows, we denote by $g_{\ell}$ the corresponding element in $\mathcal{L}^2(\mathcal{T})$ for each $\beta_{\ell}$.

In the absence of source data, $\beta_0$ can be estimated via regularized empirical risk minimization:
\[
\widehat{\beta}_{\lambda} = \underset{\beta \in \mathcal{H}(K)}{\operatorname{argmin}} \left\{
    \dfrac{1}{n_0} \sum\limits_{i=1}^{n_0} L(\beta, Z_{i0}) + \lambda \|\beta\|_{\mathcal{H}(K)}^2
\right\},
\]
where $L: \mathcal{H}(K) \times \mathcal{D}_0 \rightarrow \mathbb{R}^+$ is a loss function (\citealt{Yuan2010,cai2012Minimax}). Extending the TLasso method (\citealt{li2022transfer}) to functional data, \cite{lin2024hypothesis} propose estimating $\beta_0$ as $\widehat{\beta}_{\mathcal{S}_{h^\ast}} + \widehat{\delta}$, where $\mathcal{S}_{h^\ast} = \{ \ell\in [\kappa] : \|\delta_{\ell}\|_{\mathcal{H}(K)} \leq h^\ast \} $ indexes all ``$h^\ast$-transferable'' source models. Using their theoretical source-sample weighting and setting $n_{\mathcal S_{h^\ast}}=\sum_{\ell\in\mathcal S_{h^\ast}}n_\ell$, we write the two steps as
\begin{eqnarray*}
    \widehat{\beta}_{\mathcal{S}_{h^\ast}} &=& \underset{\beta \in \mathcal{H}(K)}{\operatorname{argmin}} \left\{
    \dfrac{1}{n_{\mathcal S_{h^\ast}}} \sum\limits_{\ell \in \mathcal{S}_{h^\ast}} \sum\limits_{i=1}^{n_{\ell}} L(\beta, Z_{i\ell}) + \lambda_1 \|\beta\|_{\mathcal{H}(K)}^2
\right\}, \\
\widehat{\delta} &=& \underset{\delta \in \mathcal{H}(K)}{\operatorname{argmin}} \left\{
    \dfrac{1}{n_0} \sum\limits_{i=1}^{n_0} L(\delta + \widehat{\beta}_{\mathcal{S}_{h^\ast}}, Z_{i0}) + \lambda_2 \|\delta\|_{\mathcal{H}(K)}^2
\right\}.
\end{eqnarray*}
Here, the loss function $L$ can be either the square loss (\citealt{orabona2009model,kuzborskij2013stability})
or a surrogate loss (\citealt{aghbalou2023hypothesis}). Unlike methods such as TLasso that adopt an all-or-nothing approach to source datasets, \cite{zhao2023residual} use importance weighting to incorporate all source observations. Inspired by this strategy, we present a key proposition for our method after introducing the following notation.

Let $f_X(\cdot)$ be the probability density function of a random variable $X$. 
The Huber loss function is
\begin{equation*}
\label{HuberLoss}
V_\theta(t)= \begin{cases}t^2, & \text { if }|t| \leq \theta, \\ 2 \theta|t|-\theta^2, & \text { otherwise }.\end{cases}
\end{equation*}
Denote $\delta_{\ell} = \beta_{\ell}-\beta_0$ and $\eta_{\ell}=\langle X_{\ell}, \delta_{\ell}\rangle_{2}+a_{\ell}-a_0$. For an auxiliary noise $\widetilde{\epsilon}_{\ell}$, define
\begin{equation}
\label{weightk}
\omega_{\ell}=\dfrac{f_{\widetilde{\epsilon}_{\ell}}\left(y-a_0- \langle X_{\ell}, \beta_0\rangle_{2}\right)}{f_{\epsilon_{\ell}}\left(y- a_{\ell} - \langle X_{\ell}, \beta_{\ell} \rangle_{2}\right)}=\dfrac{f_{\widetilde{\epsilon}_{\ell}}\left(\epsilon_{\ell}+\eta_{\ell}\right)} {f_{\epsilon_{\ell}}\left(\epsilon_{\ell}\right)}.
\end{equation}

For two random variables $X_1$ and $X_2$, we let $X_1\perp X_2$ denote that $X_1$ and $X_2$ are independent.

\begin{proposition}
\label{equivalence}
Set $z=(X,y)$. \textcolor{black}{For each $\ell\in[\kappa]$, assume that $\epsilon_\ell\perp X_\ell$ and $f_{\epsilon_\ell}(u)>0$ for all finite $u$. Also assume $0<\operatorname{Var}(\langle X_\ell,\beta\rangle_2)<\infty$ for every nonzero $\beta\in\mathcal H(K)$.} We have the following conclusions:
\begin{itemize}
\item[(1).] For each $\ell\in [\kappa]$, if $\widetilde{\epsilon}_{\ell} \perp X_{\ell}$, $\mathbb{E}(\widetilde{\epsilon}_{\ell})=0$, and $\mathbb{E}(\widetilde{\epsilon}_{\ell}^2) <+\infty$, then, 
\begin{equation}
\label{l2equiv}
\argmin_{a\in\mathbb{R},\beta\in \mathcal{H}(K)}\mathbb{E}_{z \sim \mathbb{P}_{\ell}}\left\{\omega_{\ell} (y-a-\langle X, \beta \rangle_{2})^2\right\}=(a_0,\beta_0).
\end{equation}
\item[(2).] {\color{black}\textbf{Finite-$\theta$ symmetric case.}
For each $\ell\in[\kappa]$, assume $\widetilde\epsilon_\ell\perp X_\ell$, $\mathbb E(\widetilde\epsilon_\ell)=0$, and $\mathbb E|\widetilde\epsilon_\ell|<\infty$. If additionally, $\widetilde\epsilon_\ell$ is symmetric about zero and $\Pr(|\widetilde\epsilon_\ell|<\theta)>0$, \textcolor{black}{then, for finite $\theta>0$, 
}
{\color{black}
\[
\argmin_{a\in\mathbb R,\beta\in\mathcal H(K)}
\mathbb E_{z\sim\mathbb P_\ell}
\{\omega_\ell V_\theta(y-a-\langle X,\beta\rangle_2)\}
=(a_0,\beta_0).
\]\par}}
\item[(3).] \textcolor{black}{\textbf{Diverging-$\theta$ case without symmetry.}
\textcolor{black}{For each $\ell\in[\kappa]$, assume $\widetilde\epsilon_\ell\perp X_\ell$, $\mathbb E(\widetilde\epsilon_\ell)=0$, and $\mathbb E|\widetilde\epsilon_\ell|<\infty$. 
As $\theta\to+\infty$, we have} }
\begin{equation}
\label{huberequiv}
\textcolor{black}{
\begin{array}{c}
(a_\theta^\star,\beta_\theta^\star)
=\argmin_{a\in\mathbb R,\beta\in\mathcal H(K)}
\mathbb E_{z\sim\mathbb P_\ell}\{\omega_\ell V_\theta(y-a-\langle X,\beta\rangle_2)\},\\
\beta_\theta^\star=\beta_0,\;\;a_\theta^\star\xrightarrow{\theta\to+\infty}a_0.
\end{array}
}
\end{equation}
\end{itemize}
\end{proposition}
\begin{remark}
\label{rem:auxiliary-density}
$\widetilde{{\epsilon}}_{\ell}$ need not follow any specific parametric form and may be constructed by the analyst; it only needs to satisfy the mild regularity conditions presented in Proposition \ref{equivalence}.
\end{remark}

\methodrev{Motivated by Proposition~\ref{equivalence}, we propose \underline{R}esidual-\underline{I}mportance-\underline{W}eighted Transfer FLR (\methodname{RIW-TFLR}). Our main construction, \RIWname{1}, uses the source-specific symmetrized auxiliary densities
\begin{equation}
\label{method:auxiliary-density}
f_{\widetilde\epsilon_\ell}(t)
=\frac{f_{\epsilon_\ell}(t)+f_{\epsilon_\ell}(-t)}{2},
\qquad \ell\in[\kappa].
\end{equation}
Alternative constructions \RIWname{2} and \RIWname{3} are introduced in Section~\ref{simulation}. For $j=1,2,3$, the quadratic- and Huber-loss versions of \RIWname{j} are denoted by $\ell_2$-\RIWname{j} and \RRIWname{j}, respectively, where the additional \underline{R} stands for ``robust.''} For each individual $i$, the counterpart of \eqref{weightk} is
\begin{equation}
\label{weightoracle}
\omega_{i\ell}=f_{\widetilde{\epsilon}_{\ell}}\left(\epsilon_{i\ell}+\eta_{i\ell}\right) / f_{\epsilon_{\ell}}\left(\epsilon_{i\ell}\right),\;\;\text{where}\;\;\eta_{i\ell}=\langle X_{i\ell}, \delta_{\ell}\rangle_{2}+a_{\ell}-a_0.
\end{equation}

\begin{samepage}
To ensure that the importance weights $\omega_{i\ell}$ remain bounded, we define the following transferable sample set:
{\color{black}\begin{equation}
\label{informset}\mathcal{I}_{\ell} = \left\{i \in [n_{\ell}]:\left|\epsilon_{i\ell}+\eta_{i\ell}\right| \leq A,\left|\eta_{i\ell}\right| \leq M_{\ell}\right\},
\end{equation}}
\end{samepage}
 where $A$ and $M_{\ell}$ are tuning parameters. This sample–selection rule keeps the numerator and denominator in \eqref{weightoracle} bounded under mild conditions. {\color{black}Notably, under our construction of $\mathcal{I}_{\ell}$ and $\omega_{i\ell}$, using the density of $\epsilon_{\ell}$, the induced source-target bias simplifies to\label{discussion:source-target-bias}
$\mathbb{E}_{\epsilon_{\ell}}
\left\{\omega_{i\ell}\left(\epsilon_{i\ell}+\eta_{i\ell}\right) \mathbf{I}\left(i \in \mathcal{I}_{\ell}\right)\right\} = \mathbb{E}_{\widetilde{\epsilon}_{\ell}}\left\{ \widetilde{\epsilon}_{i\ell} \mathbf{I}\left(|\widetilde{\epsilon}_{i\ell}|\leq A\right) \right\} = 0.
$}
We assume $\mathcal{I}_{\ell}$ is nonempty for all $\ell$. For the target domain, set $\mathcal I_0=[n_0]$ and $\omega_{i0}=1$ for $i\in[n_0]$. Denote $N=\sum_{\ell=0}^{\kappa}|\mathcal{I}_{\ell}|$ as the effective sample size. With known weights $\omega_{i\ell}$ and sets $\mathcal{I}_{\ell}$, we obtain oracle $\ell_2$-\RIWname{1} and oracle \RRIWname{1}; using their estimates gives estimated $\ell_2$-\RIWname{1} and estimated \RRIWname{1}.

For $a\in \mathbb{R},\;g\in \mathcal{L}^2(\mathcal{T}), \beta\in \mathcal{H}(K)$, define the residuals as
$r_{i\ell}(a,g)=y_{i\ell}-a- \left\langle   X_{i\ell}, \mathcal{L}_{K^{1/2}}(g)\right\rangle_{2}$ and $r_{i\ell}(a,\beta)=y_{i\ell}-a- \langle   X_{i\ell}, \beta\rangle_{2}.$
For oracle $\ell_2$-\RIWname{1}, define 
\begin{equation}
\label{l2solution}
(\widehat{g}_{\lambda}^{\ell_2},\widehat{a}_{\lambda}^{\ell_2})=\underset{g \in \mathcal{L}^2(\mathcal{T}),a\in \mathbb{R}}{\operatorname{argmin}}\left\{\dfrac{1}{N}\sum\limits_{\ell=0}^{\kappa} \sum\limits_{i=1}^{n_{\ell}} \omega_{i\ell} \mathbf{I}\left(i\in \mathcal{I}_{\ell}\right)r^2_{i\ell}(a,g)+\lambda\|g\|_2^2\right\}.
\end{equation}
Then $\widehat{\beta}_{\lambda}^{\ell_2}=\mathcal{L}_{K^{1/2}}(\widehat{g}_{\lambda}^{\ell_2})$, where
\begin{equation}
\label{PenalizedMLEquad}
(\widehat{\beta}_{\lambda}^{\ell_2},\widehat{a}_{\lambda}^{\ell_2})=\argmin_{\beta\in \mathcal{H}(K),a\in \mathbb{R}}\left\{\dfrac{1}{N}\sum\limits_{\ell=0}^{\kappa} \sum\limits_{i=1}^{n_{\ell}}  \omega_{i\ell} \mathbf{I}\left(i\in \mathcal{I}_{\ell}\right)r^2_{i\ell}(a,\beta)+\lambda\|\beta\|_{\mathcal{H}(K)}^2\right\}.
\end{equation}
For oracle \RRIWname{1}, define
\begin{equation}
\label{hubersolution}
(\widehat{g}_{\lambda}^{H},\widehat{a}_{\lambda}^H)=\underset{g \in \mathcal{L}^2(\mathcal{T}),a\in \mathbb{R}}{\operatorname{argmin}}\left\{\dfrac{1}{{{N}}} \sum\limits_{\ell=0}^{\kappa} \sum\limits_{i=1}^{n_{\ell}} \omega_{i\ell} \mathbf{I}\left(i\in \mathcal{I}_{\ell}\right)V_{\theta}\left(r_{i\ell}(a,g)\right)+\lambda\|g\|_2^2\right\}.
\end{equation} 
Then $\widehat{\beta}_{\lambda}^{H}=\mathcal{L}_{K^{1/2}}(\widehat{g}_{\lambda}^{H})$, where
\begin{equation}
\label{PenalizedHuber}
(\widehat{\beta}_{\lambda}^{H},\widehat{a}_{\lambda}^H)=\argmin_{\beta\in \mathcal{H}(K),\;a\in \mathbb{R}}\left\{\dfrac{1}{N} \sum\limits_{\ell=0}^{\kappa} \sum\limits_{i=1}^{n_{\ell}} \omega_{i\ell} \mathbf{I}\left(i\in \mathcal{I}_{\ell}\right)V_{\theta}\left(r_{i\ell}(a,\beta)\right)+\lambda\|\beta\|_{\mathcal{H}(K)}^2\right\}.
\end{equation}
In contrast to existing transfer-learning methods for FLR, such as \cite{hu2025transfer, jiao2025coefficient, lin2024hypothesis}, which rely on a two-step procedure of source-level selection followed by debiasing, our approach employs a unified single-stage framework.
This formulation jointly utilizes all available samples while discounting the influence of noninformative or incompatible source observations.

In practice, the weights $\omega_{i\ell}$ in \eqref{weightoracle} and the set $\mathcal{I}_{\ell}$ in \eqref{informset} are unknown. We estimate $f_{\epsilon_{\ell}}$ by one-dimensional kernel density estimation with an HPI-based bandwidth using the R package \texttt{ks}, and denote the resulting estimator by $\widehat{f}_{\epsilon_{\ell}}$.
$\mathcal{I}_{\ell}$ can be estimated by 
{\color{black}$
\widehat{\mathcal{I}}_{\ell}=\left\{i \in [n_{\ell}]:\left|\widehat{\epsilon}_{i\ell}+\widehat{\eta}_{i\ell}\right| \leq A,\left|\widehat{\eta}_{i\ell}\right| \leq M_{\ell}\right\},
$}
where $\widehat{\epsilon}_{i\ell}= y_{i\ell}-\langle X_{i\ell},\tilde{\beta}_{\ell}\rangle_{2}-\tilde{a}_{\ell}$, $\widehat{\eta}_{i\ell}=\langle X_{i\ell},\tilde{\beta}_{\ell}-\tilde{\beta}_0\rangle_{2} + \tilde{a}_{\ell}-\tilde{a}_0$ for $i \in [n_{\ell}]$, $\tilde{\beta}_{\ell}$ and $\tilde{\beta}_0$ are the initial estimates of $\beta_{\ell}$ and $\beta_0$. The weight $\omega_{i\ell}$ can be estimated by 
{\color{black}\begin{equation}
\label{estimateomega}
\widehat{\omega}_{i\ell} = \dfrac{\widehat{f}_{\widetilde{\epsilon}_{\ell}}(y_{i\ell} - \tilde{a}_0 - \langle X_{i\ell}, \tilde{\beta}_0 \rangle_{2})}{\widehat{f}_{\epsilon_{\ell}}(y_{i\ell} - \tilde{a}_{\ell} - \langle X_{i\ell}, \tilde{\beta}_{\ell} \rangle_{2})}.
\end{equation}}
However, directly plugging $\tilde{\beta}_{\ell}, \tilde{a}_{\ell}$ and $\widehat{f}_{\epsilon_{\ell}}$ into \eqref{l2solution} and \eqref{hubersolution} on the same sample leads to non-negligible bias. To avoid this, we adopt cross-fitting: split the data into three subsets $\mathcal{D}_{\ell 1}, \mathcal{D}_{\ell 2},$ and $ \mathcal{D}_{\ell 3}$, compute $\tilde{\beta}_{\ell}, \tilde{a}_{\ell}$ on $\mathcal{D}_{\ell 1}$, estimate $\widehat{f}_{\epsilon_{\ell}}$ on $\mathcal{D}_{\ell 2}$, and solve \eqref{l2solution} and \eqref{hubersolution} on $\mathcal{D}_{\ell 3}$, so that all plug-in quantities are estimated on data disjoint from that used in the final optimization. The details of the algorithm are summarized in Algorithm \ref{AlgoIWTFLR}.

Regarding the computation, we have the following representation theorem. We gather the coefficients $c_{i\ell}$ into a vector $\vc_{\ell} \in \mathbb{R}^{|\mathcal{I}_\ell|}$ for each $\ell$, and let $\vc = (\vc_0^\top,\vc_1^\top,\dots,\vc_{\kappa}^\top)^\top\in \mathbb{R}^{N}.$ Let
$\Sigma=\left\{\Sigma^{(\ell_1,\ell_2)}\right\}_{\ell_1,\ell_2=0}^{\kappa}$, where the $(i,j)$th matrix entry of $\Sigma^{(\ell_1,\ell_2)}$ is
$$
\Sigma_{i, j}^{(\ell_1, \ell_2)}=\left\langle \mathcal{L}_K\left(X_{i \ell_1}\right), \mathcal{L}_K\left(X_{j\ell_2}\right)\right\rangle_{\mathcal{H}(K)}=\int_{\mathcal{T}} \int_{\mathcal{T}} X_{i \ell_1}(t) K(t, s) X_{j \ell_2}(s) d t d s.
$$
\begin{proposition}
\label{represtheorm}
The minimizer in \eqref{PenalizedMLEquad} has the form
\begin{equation*}
\label{explicitbeta}
\widehat{\beta}^{\ell_2}_{\lambda}(\cdot) = \sum\limits_{\ell=0}^{\kappa} \sum\limits_{i \in \mathcal{I}_{\ell}}\widehat{c}_{i\ell}\int_{\mathcal{T}}K(\cdot,t)X_{i\ell}(t)dt,\quad \widehat{a}^{\ell_2}_{\lambda} = \widehat{a},\;\;\text{where}\;\;
\end{equation*}
\[
(\widehat{\vc},\widehat a )= \argmin_{\vc \in \mathbb{R}^N,\, a \in \mathbb{R}}^{} \dfrac{1}{N}\left\{\sum\limits_{\ell_1=0}^{\kappa}\sum\limits_{i\in \mathcal{I}_{\ell_1}}\omega_{i\ell_1}\left(y_{i\ell_1}-a-\sum\limits_{\ell_2=0}^{\kappa} \sum\limits_{j \in \mathcal{I}_{\ell_2}} c_{j\ell_2}\Sigma_{i,j}^{(\ell_1,\ell_2)}\right)^2 \right\}+ \lambda \vc^\top \Sigma \vc.
\]
Similarly for the minimizer in \eqref{PenalizedHuber}:
\[
(\widehat{\vc},\widehat a)= \argmin_{\vc \in \mathbb{R}^N,\, a \in \mathbb{R}}  \dfrac{1}{N}\left\{\sum\limits_{\ell_1=0}^{\kappa}\sum\limits_{i\in \mathcal{I}_{\ell_1}}\omega_{i\ell_1} V_\theta(y_{i\ell_1}-a-\sum\limits_{\ell_2=0}^{\kappa} \sum\limits_{j \in \mathcal{I}_{\ell_2}} c_{j\ell_2}\Sigma_{i,j}^{(\ell_1,\ell_2)}) \right\}+ \lambda \vc^\top \Sigma \vc.
\]
\end{proposition}

\begin{algorithm}[H]
\footnotesize
\caption{\methodname{RIW-TFLR}}
\label{AlgoIWTFLR}
\begin{algorithmic}[1]
\State {\color{black} Let $\mathcal{D}_{\ell 1},\mathcal{D}_{\ell 2},$ and $\mathcal{D}_{\ell 3}$ partition the dataset $\mathcal D_\ell$.}
\State Using subset $\mathcal{D}_{\ell 1}$, compute initial estimates
$\tilde{\beta}_{\ell}$ and $\tilde{a}_{\ell} $. The $\ell_2$-\RIWname{1} and \RRIWname{1} initial estimators are obtained by minimizing penalized least-squares and penalized Huber criteria, respectively.
\State Using subset $\mathcal{D}_{\ell 2}$, estimate the error density $\widehat{f}_{\epsilon_{\ell}} $ for each domain.
\State Using subset $\mathcal{D}_{\ell 3}$, compute transfer weights $\widehat{\omega}_{i\ell}$
and identify transferable samples:
\vspace{-15pt}
{\color{black}\begin{equation}
\label{estimateIk}
\widehat{\mathcal{I}}_{\ell 3} = \left\{ i:Z_{i\ell}\in \mathcal{D}_{\ell 3}, \left| \widehat{\epsilon}_{i\ell}+\widehat{\eta}_{i\ell}\right| \leq A, \left| \widehat{\eta}_{i\ell} \right| \leq M_{\ell} \right\}.
\end{equation}}
\vspace{-35pt}
\State To update $(\widehat{\beta}_{10}, \widehat{a}_{10})$, replace $\omega_{i\ell}$ and $\mathcal{I}_{\ell}$ in \eqref{PenalizedMLEquad} ($\ell_2$-\RIWname{1}) and \eqref{PenalizedHuber} (\RRIWname{1}) with their estimators $\widehat{\omega}_{i\ell}$ and $\widehat{\mathcal{I}}_{\ell 3}$.
\State Rotate the data partitions $\mathcal{D}_{\ell 1},\mathcal{D}_{\ell 2},$ and $\mathcal{D}_{\ell 3}$ to obtain $\widehat{\beta}_{20},\widehat{a}_{20}$ and $\widehat{\beta}_{30},\widehat{a}_{30}$, then compute final estimates:
$
\widehat{\beta} = \sum_{j=1}^3 \widehat{\beta}_{j0}/3$ and $\widehat{a} = \sum_{j=1}^3 \widehat{a}_{j0}/3.$
\end{algorithmic}
\end{algorithm}

\section{Theoretical Results}
\label{theoretical}

In this section, we provide the theoretical properties of our proposed estimator. For two real sequences $ f_n $ and $ g_n $ with $ g_n > 0 $ for all sufficiently large $ n $, we write $ f_n \asymp g_n $ if there exist constants $ 0 < c \leq C < \infty $ and a positive integer $ N_0 $ such that
$
c g_n \leq f_n \leq C g_n, \;\; \forall \, n \geq N_0.$
We write $ f_n \lesssim g_n $ if there exists a constant $ C < \infty $ and a positive integer $ N_0 $ such that $ f_n \leq C g_n, \;\; \forall \, n \geq N_0. $ 

Since our primary interest is in estimating $\beta_0$, we assume for simplicity that $a_{\ell}=0$ for every $\ell$ so that we fit  the model without an explicit intercept term. Without loss of generality, we assume $\bar{y}_{\ell} = 0$ and $\bar{X}_{\ell}(t) = 0$. \textcolor{black}{Let $(X^{\star}, y^{\star})$ be a draw from $\mathbb{P}_0$, independent of the training data. We assess the performance of $\widehat{\beta}_{\lambda}^{\ell_2}$ using the excess risk (\citealt{cai2012Minimax}):
\[
\mathcal{E}(\widehat{\beta}_{\lambda}^{\ell_2}) - \mathcal{E}(\beta_0) = \mathbb{E}_{(X^{\star}, y^{\star})} \left\{ (y^{\star} - \langle \widehat{\beta}_{\lambda}^{\ell_2}, X^{\star} \rangle_2 )^2 \right\} - \mathbb{E}_{(X^{\star}, y^{\star})} \left\{ (y^{\star} - \langle X^{\star},\beta_0 \rangle_2 )^2 \right\},
\]
the expression for $\widehat{\beta}_{\lambda}^{H}$ is  
\[
\mathcal{E}(\widehat{\beta}_{\lambda}^H) - \mathcal{E}(\beta_0) = \mathbb{E}_{(X^{\star}, y^{\star})} \left\{V_{\theta} (y^{\star} - \langle \widehat{\beta}_{\lambda}^{H}, X^{\star} \rangle_2 ) \right\} - \mathbb{E}_{(X^{\star}, y^{\star})} \left\{ V_{\theta}(y^{\star} - \langle X^{\star},\beta_0 \rangle_2 ) \right\},
\]
and the prediction risks on the target data are 
$
\mathbb{E}_{(X^{\star}, y^{\star})} \left(\langle \widehat{\beta}_{\lambda}^{\ell_2} - \beta_0, X^{\star} \rangle_2^2\right) = \| \mathcal{L}_{0}^{1/2} (\widehat{g}_{\lambda}^{\ell_2} - g_0) \|_2^2,\;\mathbb{E}_{(X^{\star}, y^{\star})} \left(\langle \widehat{\beta}_{\lambda}^{H} - \beta_0, X^{\star} \rangle_2^2 \right)= \| \mathcal{L}_{0}^{1/2} (\widehat{g}_{\lambda}^{H} - g_0) \|_2^2,
$
where $\widehat{\beta}_{\lambda}^{\ell_2}=\mathcal{L}_{K^{1/2}}(\widehat{g}_{\lambda}^{\ell_2}),\;\widehat{\beta}_{\lambda}^{H}=\mathcal{L}_{K^{1/2}}(\widehat{g}_{\lambda}^{H}),\;\;\beta_0=\mathcal{L}_{K^{1/2}}(g_0).$ Write $\widetilde\beta_\ell=\mathcal L_{K^{1/2}}(\widetilde g_\ell)$, where $\widetilde g_\ell\in\mathcal L^2(\mathcal T)$, for $\ell=0,\ldots,\kappa$. In particular, when the loss function is the quadratic loss, the excess risk coincides with the prediction risk, i.e.,
$\mathbb{E}_{(X^{\star}, y^{\star})} \left(\langle \widehat{\beta}_{\lambda}^{\ell_2} - \beta_0, X^{\star} \rangle_2^2\right) = \mathcal{E}(\widehat{\beta}_{\lambda}^{\ell_2}) - \mathcal{E}(\beta_0).$}
We first impose the following assumptions.

\begin{assumption}
\label{f0l2}
Suppose $\beta_0 \in \mathcal{H}(K)$ and there exists a $g_0 \in \mathcal{L}^2(\mathcal{T})$ such that $\beta_0=\mathcal{L}_{K^{1/2}}(g_0)$.
\end{assumption}

\begin{assumption}
\label{assumponEigenvalue}
Suppose that the eigenvalue decay rate of $\mathcal{L}_{0}$ is $2r$, i.e.,
$s_{j,0} \asymp j^{-2r},\;\;\forall j \geq 1,$
where $\{s_{j,0}\}_{j \geq 1}$ and $\{\phi_j\}_{j \geq 1}$ are the eigenvalues and eigenfunctions of $\mathcal{L}_{0} = \mathcal{L}_{K^{1/2}C_{0}K^{1/2}}$, respectively. 
\end{assumption}

\begin{remark}
The assumption of polynomial eigenvalue decay is standard in the FLR literature 
(e.g., \citealt{cai2012Minimax}, \citealt{Kokoszka2017}, \citealt{lin2024hypothesis}). Smoothness in transfer learning motivates an RKHS framework where $\mathcal L_0$ has this decay, with Sobolev spaces as a standard example.
\end{remark}

\begin{assumption} 
\label{assumponepsilon}
For each $\ell \in \{0\} \cup [\kappa]$,  assume $\epsilon_{\ell}\perp X_{\ell}$,  $\mathbb{E}(\epsilon_{\ell})=0$, and 
$\sigma^2=\max\limits_{\ell\in \{0\}\cup [\kappa]}\mathbb{E}(\epsilon_{\ell}^2)<+\infty$.
\end{assumption}

\begin{remark}
The finite-variance assumption ensures a well-defined squared-loss risk and is standard in functional linear regression; see \cite{Yuan2010}, \cite{cai2012Minimax}, and \cite{lin2024hypothesis}.
\end{remark}

{\color{black}
Denote $C_{\ell}(s,t)=\mathbb{E}\left\{X_{\ell}(s)X_{\ell}(t)\right\},$ $C_{\mathcal{I}_{\ell}}(s,t)=\mathbb{E}\left\{X_{i\ell}(s)X_{i\ell}(t)\mid i\in\mathcal{I}_{\ell}\right\}$ and denote $\mathcal{L}_{\ell}=\mathcal{L}_{K^{1/2}C_{\ell}K^{1/2}}$, and $\mathcal{L}_{\mathcal{I}_{\ell}}=\mathcal{L}_{K^{1/2}C_{\mathcal{I}_{\ell}}K^{1/2}}$. Define $p_0=1$ and $p_{\ell}=\Pr(i\in \mathcal{I}_{\ell}), \ell\in [\kappa]$. For $\ell\in \{0\}\cup [\kappa]$, denote 
 $\alpha_{\ell}=n_{\ell}p_{\ell}/\mathbb{E}(N)$. Define $s_{j,\mathcal I_\ell}=\langle\mathcal L_{\mathcal I_\ell}\phi_j,\phi_j\rangle_2$, $j\ge1$. Define $\mathcal{L}_{\mathcal{I}} = \sum_{\ell=0}^{\kappa} \alpha_{\ell} \mathcal{L}_{\mathcal{I}_{\ell}}.$

\begin{assumption}
\label{assumponLoss}
(1).$\mathcal{L}_{0}$ commutes with $\mathcal{L}_{\ell}$, i.e., $\mathcal{L}_{0} \mathcal{L}_{\ell}=\mathcal{L}_{\ell} \mathcal{L}_{0}$, and
$
s_{j,\ell}=\left\langle \mathcal{L}_{\ell}\left(\phi_{j}\right), \phi_{j}\right\rangle_2 \asymp s_{j,0},\; j \geq 1.
$ (2).$\mathcal{L}_{0}$ commutes with $\mathcal{L}_{\mathcal{I}}$, i.e., $\mathcal{L}_{0} \mathcal{L}_{\mathcal{I}}=\mathcal{L}_{\mathcal{I}} \mathcal{L}_{0}$, and
$
s_{j,\mathcal{I}}=\left\langle \mathcal{L}_{\mathcal{I}}\left(\phi_{j}\right), \phi_{j}\right\rangle_2 \asymp s_{j,0},\; j \geq 1.
$
\end{assumption}

\begin{remark}
\label{rem:screened-covariance}
Part (1) of Assumption~\ref{assumponLoss} has the same form as
Assumption 4.2(1) of \citet{lin2024hypothesis}. Part (2) extends these
conditions to the screened pooled operator $\mathcal L_{\mathcal I}$,
with eigenvalue comparability playing a role analogous to the aggregate
restricted eigenvalue condition in Condition~4 of \citet{zhao2023residual}.
\end{remark}

\begin{assumption}
\label{assumonX}
There exists a positive constant $C$ independent of $n$
such that for all $f\in L^2(\mathcal T)$,
\[
\sum_{\ell=0}^{\kappa}\alpha_\ell
\mathbb E\left(
\omega_{i\ell}^2
\left\langle \mathcal L_{K^{1/2}}(X_{i\ell}),f\right\rangle_2^4
\mid i\in\mathcal{I}_\ell
\right)\le
C\left\{
\sum_{\ell=0}^{\kappa}\alpha_\ell
\mathbb E\left(
\omega_{i\ell}
\left\langle \mathcal L_{K^{1/2}}(X_{i\ell}),f\right\rangle_2^2
\mid i\in\mathcal{I}_\ell
\right)
\right\}^2 .
\]

\end{assumption}

\begin{remark}
\label{rem:weighted-moments}
Assumption~\ref{assumonX} imposes a conditional, weighted fourth-moment bound at the aggregation level. Related unconditional {\color{black}bounds on the kurtosis of linear projections are standard moment conditions} in functional linear regression \citep{Hall2007,Yuan2010,cai2012Minimax}.
\end{remark}

\begin{assumption}
\label{conditionS1}
{\color{black}There exist constants
$0<m_\epsilon\le M_\epsilon<\infty$ such that,
\[
 m_\epsilon
 \le f_{\epsilon_{\ell}}(u)
 \le M_\epsilon,
\;\;
 \ell\in\{0\}\cup[\kappa],\quad |u|\le A+M_{\ell}.
\]\par}
\end{assumption}

\subsection{Oracle \RIWname{1}}
The expected effective sample size is $n=\mathbb{E}(N)=\sum_{\ell=0}^{\kappa}n_{\ell}p_{\ell}$. For $\ell\in \{0\}\cup [\kappa]$, denote $d_{\ell}^2=\int_{\mathcal{T}}\int_{\mathcal{T}}\delta_{\ell}(t)C_{\ell}(s,t)\delta_{\ell}(s)dsdt$,
and the transfer bias is represented by $\tau=\sum_{\ell=1}^\kappa \alpha_{\ell} d_{\ell}^2.$ The difference between the source data sets and the target data is measured by
$\zeta=\sum_{\ell=1}^\kappa \alpha_{\ell}\left\|\left(\mathcal{L}_{0}+\lambda \mathbf{I}\right)^{1/2}\left(g_{\ell}-g_0\right)\right\|_2^2.$

\begin{theorem}[Excess risk of oracle $\ell_2$-\RIWname{1}]
\label{uppquadRIW}
Provided that Assumptions \ref{f0l2} to \ref{conditionS1} hold for ${\mathcal{I}_{\ell}}$, and the terms $\omega_{i\ell}$ and ${\mathcal{I}_{\ell}}$ are correctly specified, the excess risk of the oracle \methodname{RIW} is given by:
{\color{black}$
 \mathcal{E}(\widehat{\beta}_{\lambda}^{\,\ell_2}) - \mathcal{E}(\beta_0) =O_{\mathbb{P}}\left\{\left(\sigma^2+\left\|g_0\right\|_{2}^2\right)n^{-2r/(2r+1)}\right\},$}
provided that $\lambda \asymp n^{-2r/(2r+1)}$, where $\lambda$ is the regularization parameter.
\end{theorem}

\begin{remark}
Our oracle $\ell_2$-\RIWname{1} rate $O_{\mathbb P}\{n^{-2r/(2r+1)}\}$ depends on the effective sample size $n$, with $n\asymp\sum_{\ell=0}^{\kappa}n_\ell$ when $p_\ell\asymp1$.
{\color{black}For centered Gaussian designs, this holds when $M_\ell\gtrsim d_\ell$, since $p_\ell\asymp\min\{M_\ell/d_\ell,1\}$.}
By contrast, the oracle \methodname{TL-FLR} bound of \citet{lin2024hypothesis}, retaining noise dependence from their proof, contains $n_{\mathcal S_{h^\ast}}^{-2r/(2r+1)}$ and $n_0^{-2r/(2r+1)}\{\sigma^2+(h^\ast)^2\}/\|\beta_{\mathcal S_{h^\ast}}\|_{\mathcal H(K)}^2$. Its known informative set is $\mathcal S_{h^\ast}=\{\ell\in[\kappa]:\|\beta_\ell-\beta_0\|_{\mathcal H(K)}\le h^\ast\}$, where $h^\ast$ is the RKHS-distance threshold. Here, $n_{\mathcal S_{h^\ast}}=\sum_{\ell\in\mathcal S_{h^\ast}}n_\ell$ and
\[
\beta_{\mathcal S_{h^\ast}}=\argmin_{\beta\in\mathcal H(K)}\left\{\sum_{\ell\in\mathcal S_{h^\ast}}\frac{n_\ell}{n_{\mathcal S_{h^\ast}}}\mathbb E(y_\ell-\langle X_\ell,\beta\rangle_2)^2\right\}.
\]
For fixed positive $\sigma^2$ and $0<\|\beta_{\mathcal S_{h^\ast}}\|_{\mathcal H(K)}\le C$, this bound retains a term of at least order $n_0^{-2r/(2r+1)}$. When $n/n_0\to\infty$, our oracle bound is of strictly smaller order than both this bound and the target-only minimax benchmark $n_0^{-2r/(2r+1)}$ of \citet{cai2012Minimax}.
\end{remark}

\begin{remark}
The proof of Theorem~\ref{uppquadRIW} addresses two technical challenges. First, residual importance weights $\omega_{i\ell}$ require control of source--target discrepancy and empirical covariance operators. Symmetrization and screening eliminate the source--target bias term. Second, the functional setting requires controlling infinite-dimensional operators, unlike the finite-dimensional analysis of \citet{zhao2023residual}. Our quadratic $\mathcal L^2(\mathcal T)$ penalty yields an explicit estimator. Using an intermediate function, we separate approximation and estimation errors and bound both via the operator techniques of \citet{cai2012Minimax}.
\end{remark}

When the quadratic loss is replaced by the Huber loss, we impose the following weaker assumptions in place of Assumptions \ref{f0l2}, \ref{assumponEigenvalue} and \ref{assumponepsilon}.

\begin{assumptionp}
\label{assumonsmmoth}
Assume $g_0=\mathcal{L}_{0}^v(q_0)$ for some $v \in[0,{1}/{2}]$ and $q_0 \in \mathcal{L}^2(\mathcal{T})$, where 
$\beta_0 \in \mathcal{H}(K)$,  $\beta_0=\mathcal{L}_{K^{1/2}}(g_0)$.
\end{assumptionp}

\begin{remark}
Assumption \ref{assumonsmmoth}, from \cite{peng2024functional}, imposes smoothness on $\beta_0$, where a larger $v$ indicates a smoother function. It reduces to Assumption \ref{f0l2} when $v=0$. For $q_0 = \sum_{j=1}^{\infty} \langle q_0, \phi_j \rangle_2 \phi_j$, the operator acts as $\mathcal{L}_{0}^v(q_0) = \sum_j s_{j,0}^v \langle q_0, \phi_j \rangle_2 \phi_j$. This assumption is equivalent to the summability condition $\sum_{j=1}^\infty g_{0j}^2 / (s_{j,0})^{2v} < \infty$, where $g_{0j} = \langle g_0, \phi_j \rangle_2$. When $s_{j,0} \asymp j^{-2r}$, a sufficient condition is $g_{0j} = O(j^{-2rv - 1/2 - \varepsilon})$ for some $\varepsilon > 0$.
\end{remark}
\begin{assumptionp}
\label{assumponfandg}
The covariance operator $\mathcal{L}_{0}$ is trace-class, i.e., $\mbox{tr}(\mathcal{L}_0)<\infty$. \textcolor{black}{Moreover, there exists $\eta\in(0,1]$ such that $\mathcal{N}(\lambda)=\operatorname{tr}\left\{(\mathcal{L}_{0}+\lambda I)^{-1} \mathcal{L}_{0}\right\} \leq C \lambda^{-\eta},$ where $C$ is a positive constant independent of $\lambda$.}
\end{assumptionp}

\begin{remark}
This assumption originates from \cite{peng2024functional}. Suppose the eigenvalues of $\mathcal{L}_{0}$ satisfy $s_{j,0} \asymp j^{-2r}$ for some $r > 1/2$ (Assumption \ref{assumponEigenvalue}). Then,
$
\mathcal{N}(\lambda)=\sum_{j=1}^\infty s_{j,0}/(s_{j,0} + \lambda)
\;\le\; C\,\lambda^{-1/(2r)}.
$
Furthermore, since
$
\mathcal{N}(\lambda)
\le \sum_{j=1}^\infty s_{j,0}/\lambda
= \lambda^{-1}\,\tr(\mathcal{L}_{0}),
$
the same bound holds for the boundary case $\eta=1.$
\end{remark}

\begin{assumptionp}
\label{epsilonexpectation}
Assume $\epsilon_{\ell}$ is independent of $X_{\ell}$, $\ell\in  \{0\} \cup [\kappa]$. Moreover, $\mathbb{E}(\epsilon_{\ell})=0$, and there exists a constant $p\in(0,1]$ such that 
$
\sigma_p=\max_{\ell\in \{0\}\cup [\kappa]}\mathbb{E}\left(|\epsilon_{\ell}|^{1+p}\right)<\infty.
$

\end{assumptionp}

\begin{remark}
Assumption \ref{epsilonexpectation} represents a key departure from the standard least-squares framework, which typically assumes a finite second moment \citep{Yuan2010,cai2012Minimax,lin2024hypothesis}.
\end{remark}

{\color{black}\begin{theorem}[Excess risk of oracle \RRIWname{1}]
\label{upponadptRIW}
Suppose Assumptions \ref{assumonsmmoth}-\ref{epsilonexpectation} and \ref{assumponLoss}-\ref{conditionS1} hold and that the weights $\omega_{i\ell}$ and selection sets $\mathcal I_\ell$ are correctly specified. Setting the regularization parameter $
\lambda\asymp n^{-2p\gamma/(2v+1)}$ and the threshold $\theta\asymp n^{\gamma}$, $\gamma=(2v+1)/\{(2v+1)(1+p)+2\eta p\}$, we have
$$
\max\left\{\left|\mathcal{E}(\widehat{\beta}_{\lambda}^{ \,H})-\mathcal{E}\left({\beta_0}\right)\right|,\left\|(\mathcal{L}_0+\lambda \mathbf{I})^{1 / 2}\left(\widehat{g}_{\lambda}^{ H}-g_0\right)\right\|_2^2\right\}=O_{\mathbb{P}}\left(\left(\sigma_p+\left\|q_0\right\|_2^2\right) n^{-2 \gamma p}\right).
$$
\end{theorem}

\begin{remark}
\label{thm2remark}
The prediction error satisfies
\[
\|\mathcal L_0^{1/2}(\widehat g_\lambda^H-g_0)\|_2^2
\le\|(\mathcal L_0+\lambda\mathbf I)^{1/2}(\widehat g_\lambda^H-g_0)\|_2^2
=O_{\mathbb P}(n^{-2\gamma p}).
\]
For $p=1$ and $\eta=1/(2r)$ with $r>1/2$, the rate improves with $v$. At $v=0$, it recovers $O_{\mathbb P}\{n^{-2r/(2r+1)}\}$ in Theorem~\ref{uppquadRIW}, exhibiting the phase transition from the heavy-tailed Huber regime to the finite-variance quadratic regime. When $n/n_0\to\infty$, both errors have upper-bound rates strictly faster than the target-only benchmark $n_0^{-2\gamma p}$ in \citet{peng2024functional}, which becomes $n_0^{-2r/(2r+1)}$ in this quadratic-rate case.
\end{remark}}

\begin{remark}
Extending the analysis of \citet{peng2024functional} to our transfer setting involves two additional challenges. First, residual weighting and screening require control of score terms, with $\mathbb E\{\omega_{i\ell}\dot V_\theta(\eta_{i\ell}+\epsilon_{i\ell})\mid X_{i\ell},i\in\mathcal I_\ell\}=0$ for $\ell\in[\kappa]$ by symmetry. Second, screened covariance operators must be compared with the target operator to establish local curvature. Sample-size weighting combines these bounds in the regularized target-domain norm, yielding an effective-sample-size rate.
\end{remark}

\subsection{Estimated \RIWname{1}}

We now analyze the estimated \RIWname{1} procedures from Section~\ref{methodology}. \textcolor{black}{Replacing the unknown selection sets $\mathcal{I}_{\ell}$ and weights $\omega_{i\ell}$ in \eqref{PenalizedMLEquad} and \eqref{PenalizedHuber} with their estimates gives $\widehat{\beta}_{\mathrm{est},\lambda}^{\ell_2}$ and $\widehat{\beta}_{\mathrm{est},\lambda}^{H}$.} We examine how these estimation errors affect the excess risk. For a set $S$, we let $|S|$ denote its cardinality.

We first consider the estimators $\widehat{\mathcal{I}}_{\ell j}$ from \eqref{estimateIk} for $j=1,2,3$, which estimate
{\color{black}$
\mathcal{I}_{\ell j} = \left\{i:Z_{i\ell}\in \mathcal{D}_{\ell j}, \left|\epsilon_{i\ell}+\eta_{i\ell} \right| \leq A, \left|\eta_{i\ell}\right| \leq M_{\ell}\right\}.
$}
We also analyze the corresponding weight estimators $\widehat{\omega}_{i\ell}$ defined in \eqref{estimateomega}. We introduce the following two assumptions, which are adapted from \cite{zhao2023residual}.

\begin{assumption}
\label{conditionS2}
For $\ell\in \{0\}\cup [\kappa]$, the initial estimator $\tilde{\beta}_{\ell}$ of $\beta_{\ell}$ is defined in Algorithm \ref{AlgoIWTFLR}. In both $\ell_2$-\RIWname{1} and \RRIWname{1}, we assume 
 $\gamma_{n\ell}= o_{\mathbb{P}}(1)$ and $\alpha_n = o_{\mathbb{P}}(1)$
where
\[
\gamma_{n\ell}=\max_{1\leq i\leq n_\ell}|\langle X_{i\ell},\widetilde\beta_\ell-\beta_\ell\rangle_2|,\qquad\textcolor{black}{\alpha_n}={\color{black}2\max_{\substack{0\leq\ell\leq\kappa\\1\leq i\leq n_\ell}}\max_{k\in\{0,\ell\}}|\langle X_{i\ell},\widetilde\beta_k-\beta_k\rangle_2|.}
\]
\end{assumption}
To establish the properties of $\widehat{\mathcal{I}}_{\ell j}$, we employ a bounding strategy for this set, for which we define:
{\color{black}\[
\begin{aligned}
\mathcal{I}_{\ell j}^{-} &= \left\{i:Z_{i\ell}\in \mathcal{D}_{\ell j}, \left|\epsilon_{i\ell} + \eta_{i\ell}\right| \leq A - \alpha_n, \left|\eta_{i\ell}\right| \leq M_{\ell} - \alpha_n\right\}, \\
\mathcal{I}_{\ell j}^{+} &= \left\{i:Z_{i\ell}\in \mathcal{D}_{\ell j}, \left|\epsilon_{i\ell} + \eta_{i\ell}\right| \leq A + \alpha_n, \left|\eta_{i\ell}\right| \leq M_\ell + \alpha_n\right\},
\end{aligned}
\]}
which serve as lower and upper bounds, respectively. 

\begin{remark}
For each source $\ell$, the initial estimator for $\ell_2$-\RIWname{1} minimizes a ridge least-squares criterion  as in \cite{cai2012Minimax}, requiring $\mathbb{E}(\epsilon_{\ell}^2) < +\infty$, whereas the initial estimator for \RRIWname{1} minimizes a ridge Huber criterion as in \cite{peng2024functional}.
\end{remark}

\begin{assumption}
\label{conditionS3} 
{\color{black}For $\ell\in[\kappa]$, $f_{\epsilon_\ell}$ is differentiable on $\mathbb R$, with $f_{\epsilon_\ell}$ and $f'_{\epsilon_\ell}$ bounded.}
The density-estimation kernel is symmetric with bounded continuous first derivative, and $b_\ell=o(1)$, $b_\ell^2\gg\gamma_{n\ell}$, {\color{black}$n_\ell b_\ell/\log n_\ell\to\infty$}.
\end{assumption}
\begin{lemma}
\label{estnerror}
Suppose Assumptions \ref{conditionS1} - \ref{conditionS2} hold. For $\ell\in [\kappa]$ and $j=1,2,3$, we have
the following conclusions: (i) $\mathcal{I}_{\ell j}^{-} \subseteq \widehat{\mathcal{I}}_{\ell j} \subseteq \mathcal{I}_{\ell j}^{+}$;
{\color{black}(ii) $|\mathcal I^-_{\ell j}|\asymp
\mathbb E(|\mathcal I^-_{\ell j}|)\asymp
\mathbb E(|\mathcal I_{\ell j}|)\asymp
\mathbb E(|\widehat{\mathcal I}_{\ell j}|)$ with probability tending to one.}
\end{lemma}
\begin{lemma}
\label{estferror}
Suppose Assumptions \ref{conditionS1} -\ref{conditionS3} hold. Then for $\ell\in [\kappa]$,
$
\sup_t \left|\widehat{f}_{\epsilon_{\ell}}(t) - f_{\epsilon_{\ell}}(t)\right| = O_{\mathbb{P}}\left(q_{n\ell}\right),
$
where $q_{n\ell} = u_{n\ell} + v_{n\ell}$, with $u_{n\ell} = \gamma_{n\ell} / b_{\ell}^2 = o_{\mathbb P}(1)$ and $v_{n\ell} = b_{\ell}^2 + \left\{\log n_{\ell} / (n_{\ell} b_{\ell})\right\}^{1/2}= o(1)$.
\end{lemma}

{\color{black}\begin{remark}
\label{rem:kde-bandwidth}
The bandwidth used in the numerical studies is specified in Section~\ref{supp:tuning-computation} of the Supplement.
\end{remark}}

{\color{black}
To isolate density-estimation error, define
$
\widetilde\omega_{i\ell}
=f_{\widetilde\epsilon_\ell}(\epsilon_{i\ell}+\eta_{i\ell}-r_{i\ell0})/
f_{\epsilon_\ell}(\epsilon_{i\ell}),$ $
r_{i\ell0}=\langle X_{i\ell},\widetilde\beta_0-\beta_0\rangle_2.$
\par}
{\color{black}\begin{lemma}
\label{estomegaerror}
Suppose Assumptions \ref{conditionS1} - \ref{conditionS3} hold. For $j\in [3]$, as $\min_{0 \leq \ell \leq \kappa} n_{\ell} \rightarrow \infty$,
$
 \max_{i \in \widehat{\mathcal{I}}_{\ell j}} \left|\widehat{\omega}_{i\ell} / \widetilde{\omega}_{i\ell} - 1\right|  = O_{\mathbb{P}}\left(q_{n\ell}\right),
$
where  $q_{n\ell}$ is defined in Lemma \ref{estferror}.
\end{lemma}}

{\color{black}
For the estimated procedures, we use the following counterparts of
Assumptions~\ref{assumponLoss} and~\ref{assumonX}. For fold $j=3$, write
$\widehat\alpha_\ell
=|\widehat{\mathcal I}_{\ell3}|/\bigl(\sum_{k=0}^{\kappa}|\widehat{\mathcal I}_{k3}|\bigr),\quad
\mathcal L_{\widehat{\mathcal I}}
=\sum_{\ell=0}^{\kappa}\widehat\alpha_\ell
\mathcal L_{\widehat{\mathcal I}_{\ell3}}$.
The conditions below are required for each of the three folds, with
the fold index changed accordingly.

{\color{black}
\begin{assumptionp}
\label{assumponLossEstimated}
Part (1) of Assumption~\ref{assumponLoss} is retained. In place of
Part (2), we assume that, with probability tending to one,
$\mathcal L_0\mathcal L_{\widehat{\mathcal I}}
=\mathcal L_{\widehat{\mathcal I}}\mathcal L_0$ and
$s_{j,\widehat{\mathcal I}}
=\langle\mathcal L_{\widehat{\mathcal I}}\phi_j,\phi_j\rangle_2
\asymp s_{j,0}$ for all $j\ge1$.
\end{assumptionp}

\begin{assumptionp}
\label{assumonXEstimated}
There exists a positive constant $C$ independent of $n$ such that,
with probability tending to one, for all $f\in L^2(\mathcal T)$,
\[
\sum_{\ell=0}^{\kappa}\widehat\alpha_\ell
\mathbb E\left(
\widehat\omega_{i\ell}^{\,2}
\left\langle\mathcal L_{K^{1/2}}(X_{i\ell}),f\right\rangle_2^4
\mid i\in\widehat{\mathcal I}_{\ell3}\right)\le C\left\{\sum_{\ell=0}^{\kappa}\widehat\alpha_\ell
\mathbb E\left(
\widehat\omega_{i\ell}
\left\langle\mathcal L_{K^{1/2}}(X_{i\ell}),f\right\rangle_2^2
\mid i\in\widehat{\mathcal I}_{\ell3}\right)\right\}^2.
\]
\end{assumptionp}

\begin{remark}
Assumptions~\ref{assumponLossEstimated} and~\ref{assumonXEstimated}
are counterparts of Assumptions~\ref{assumponLoss} and~\ref{assumonX}
for estimated screening and weights. Assumption~\ref{assumponLoss}(1)
is retained, while Part (2) and Assumption~\ref{assumonX} use the estimated
screening sets $\widehat{\mathcal I}_{\ell3}$ and weights
$\widehat\omega_{i\ell}$ in place of $\mathcal I_\ell$ and $\omega_{i\ell}$,
with the corresponding sample proportions. In the functional setting, these
assumptions jointly play a role analogous to the estimated RE condition
in Condition~5 of \citet{zhao2023residual}.
\end{remark}
}}

{\color{black}\begin{theorem}[Excess risk of estimated $\ell_2$-\RIWname{1}]
\label{estl2IWTFLR}
Suppose Assumptions \ref{f0l2}--\ref{assumponepsilon},
\ref{assumponLossEstimated}--\ref{assumonXEstimated}, and
\ref{conditionS1}--\ref{conditionS3} hold. Then the excess risk of the estimated $\ell_2$-\RIWname{1} estimator satisfies  
\begin{eqnarray*}
&&\mathcal{E}(\widehat{\beta}_{\mathrm{est},\lambda}^{\,\ell_2}) - \mathcal{E}({\beta}_0) 
=  O_{\mathbb{P}}\left[\left(\sigma^2+\left\|g_0\right\|_2^2\right) n^{-2 r /(2 r+1)}+\sum_{\ell=1}^\kappa \alpha_{\ell} q_{n \ell}^2\right. \\ &&\left.+\left\{\left(\sum_{\ell=1}^\kappa \alpha_{\ell}\left(M_{\ell}^2+\left\|\mathcal{L}_{\ell}^{1 / 2}\left(\widetilde{g}_{\ell}-g_{\ell}\right)\right\|_2^2\right)+\tau\right) \wedge\left\|\mathcal{L}_0^{1 / 2}\left(\widetilde{g}_0-g_0\right)\right\|_2^2\right\}\right],
\end{eqnarray*}
provided that the regularization parameter $\lambda$ satisfies $\lambda \asymp n^{-2r/(2r+1)}$.

\end{theorem}}

{\color{black}\begin{remark}
\label{finalargue}
The bound has three components: the pooled rate
$n^{-2r/(2r+1)}$, the density-estimation price
$\sum_{\ell=1}^{\kappa}\alpha_\ell q_{n\ell}^2$,
and a transfer-error term. The latter involves truncation
$M_\ell^2$, source-pilot prediction error
$\|\mathcal L_\ell^{1/2}(\widetilde g_\ell-g_\ell)\|_2^2$,
and transfer bias $\tau$, but is capped by the target-pilot
prediction error. Under the stated assumptions, choosing
$\lambda_0\asymp n_0^{-2r/(2r+1)}$ for the target pilot yields
$\|\mathcal L_0^{1/2}(\widetilde g_0-g_0)\|_2^2
=O_{\mathbb P}\{n_0^{-2r/(2r+1)}\}$
\citep{cai2012Minimax}.
Thus, if the density-estimation price is negligible relative
to this rate, the resulting upper-bound rate is no worse than
the target-only benchmark and the stated oracle
\methodname{TL-FLR} and \methodname{SATL} upper bounds
of \citet{lin2024hypothesis}.

With sufficiently large source samples relative to $n_0$,
such that $n/n_0\to\infty$, both the density-estimation price
$\sum_{\ell=1}^{\kappa}\alpha_\ell q_{n\ell}^2$ and the
weighted source-pilot error
$\sum_{\ell=1}^{\kappa}\alpha_\ell
\|\mathcal L_\ell^{1/2}(\widetilde g_\ell-g_\ell)\|_2^2$
can be $o_{\mathbb P}\{n_0^{-2r/(2r+1)}\}$.
Together with
$\max_{\ell\in[\kappa]}M_\ell^2+\tau
=o_{\mathbb P}\{n_0^{-2r/(2r+1)}\}$,
these rates imply that the excess risk is
$o_{\mathbb P}\{n_0^{-2r/(2r+1)}\}$,
provided that the assumptions of Theorem~\ref{estl2IWTFLR}
remain valid for the chosen threshold sequences.
This yields a strictly faster upper-bound rate than the
target-only benchmark.
\end{remark}}

{\color{black}\begin{theorem}[Excess risk of estimated \RRIWname{1}]
\label{estRIWTFLR}
Under Assumptions \ref{assumonsmmoth}--\ref{epsilonexpectation},
\ref{assumponLossEstimated}--\ref{assumonXEstimated}, and
\ref{conditionS1}--\ref{conditionS3},
setting the regularization parameters $
\lambda\asymp n^{-2p\gamma/(2v+1)}$ and $\lambda_\ell\asymp n_\ell^{-2p\gamma/(2v+1)}$ for $\ell=0,\ldots,\kappa$, and the threshold $\theta\asymp n^{\gamma}$, $\gamma=(2v+1)/\{(2v+1)(1+p)+2\eta p\}$,
we have the following results:
\begin{eqnarray*}
&&\max\left\{\left|\mathcal{E}\left(\widehat{\beta}_{\mathrm{est},\lambda}^{ \,H}\right)-\mathcal{E}\left(\beta_0\right)\right|,\|(\mathcal{L}_0+\lambda \mathbf{I})^{1/2}(\widehat{g}_{\mathrm{est},\lambda}^H-g_0)\|_2^2\right\}\\
&&=O_{\mathbb{P}}\left[\left(\sigma_p+\left\|q_0\right\|_2^2\right) n^{-2 p \gamma}+\sum_{\ell=1}^\kappa \alpha_{\ell} q_{n \ell}^2\right.\\
&&\left.+\left\{\left(\sum_{\ell=1}^\kappa \alpha_{\ell}\left(M_{\ell}^2+\left\|\left(\mathcal{L}_{\ell}+\lambda_{\ell}\mathbf{I}\right)^{1 / 2}\left(\widetilde{g}_{\ell}-g_{\ell}\right)\right\|_2^2\right)+\zeta\right) \wedge\left\|\left(\mathcal{L}_0+\lambda_0 \mathbf{I}\right)^{1 / 2}\left(\widetilde{g}_0-g_0\right)\right\|_2^2\right\}\right] .
\end{eqnarray*}
\end{theorem}}

{\color{black}\begin{remark}
\label{rem:estimated-huber}
The bound consists of the pooled rate $n^{-2p\gamma}$, the density-estimation price $\sum_{\ell=1}^{\kappa}\alpha_\ell q_{n\ell}^2$, and the transfer-error term $\{\sum_{\ell=1}^{\kappa}\alpha_\ell(M_\ell^2+\|(\mathcal L_\ell+\lambda_\ell\mathbf I)^{1/2}(\widetilde g_\ell-g_\ell)\|_2^2)+\zeta\}\wedge\|(\mathcal L_0+\lambda_0\mathbf I)^{1/2}(\widetilde g_0-g_0)\|_2^2$.
For sufficiently large source samples, the density-estimation price $\sum_{\ell=1}^{\kappa}\alpha_\ell q_{n\ell}^2$ can be $o_{\mathbb P}(n_0^{-2p\gamma})$. The minimum caps the transfer-error term at the regularized target-pilot error $\|(\mathcal L_0+\lambda_0\mathbf I)^{1/2}(\widetilde g_0-g_0)\|_2^2=O_{\mathbb P}(n_0^{-2p\gamma})$ \citep{peng2024functional}. Since $\|\mathcal L_0^{1/2}(\widehat g_{\mathrm{est},\lambda}^{H}-g_0)\|_2^2\le\|(\mathcal L_0+\lambda\mathbf I)^{1/2}(\widehat g_{\mathrm{est},\lambda}^{H}-g_0)\|_2^2$, prediction error shares the excess-risk upper-bound rate.
When $v=0$, $\zeta$ contributes order $\tau$ to the excess-risk bound. Taking $p=1$ and $\eta=1/(2r)$ with $r>1/2$ recovers the $\ell_2$-\RIWname{1} pooled rate $n^{-2r/(2r+1)}$, exhibiting the phase transition from the heavy-tailed Huber to the finite-variance quadratic regime.
\end{remark}}

}
{\color{black}
\section{Simulation}
\label{simulation}

In this section, we evaluate the performance of the proposed procedures under a variety of scenarios. Tuning parameters and data-generating processes are specified in Sections~\ref{supp:tuning-computation} and~\ref{supp:data-settings} of the Supplement, respectively.

The following methods are included in our comparison: 
(i) \methodname{Target}: utilizes only the target observations.
(ii) \methodname{Naive}: \methodrev{pools all source data for initial fitting and then calibrates with target data, following the two-stage \methodname{TL-FLR} framework of \cite{lin2024hypothesis}.}
(iii) \methodname{DetectTL}, \methodname{EWATL}, and \methodname{SATL} from \cite{lin2024hypothesis}. \methodrev{\methodname{EWATL} and \methodname{SATL} use exponential-weighting-based aggregation and sparse aggregation, respectively. \methodname{DetectTL} adapts the validation-based selection of \cite{tian2023transfer} to RKHS-regularized fits, followed by two-stage \methodname{TL-FLR}.}
(iv) \RIWname{1}, \RIWname{2}, and \RIWname{3}, which differ in their definitions of the active set and weighting scheme:
\begingroup
\interdisplaylinepenalty=0
\begin{eqnarray*}
\RIWname{1}:\;\;\widehat{\mathcal{I}}^{(1)}_{\ell}
&=&
\left\{
i:Z_{i\ell}\in \mathcal D_{\ell3},
|\widehat{\epsilon}_{i\ell}+\widehat\eta_{i\ell}|\leq A,\ 
|\widehat\eta_{i\ell}|\leq M
\right\},\;
\\* \widehat\omega^{(1)}_{i\ell}
&=&
\frac{
\widehat{f}_{\epsilon_{\ell}}
(\widehat{\epsilon}_{i\ell}+\widehat\eta_{i\ell})
+
\widehat{f}_{\epsilon_{\ell}}
(-\widehat{\epsilon}_{i\ell}-\widehat\eta_{i\ell})
}{
2\widehat{f}_{\epsilon_{\ell}}(\widehat{\epsilon}_{i\ell})
};\\
\RIWname{2}:\;\;\widehat{\mathcal{I}}^{(2)}_{\ell}
&=&
\left\{
i:Z_{i\ell}\in \mathcal D_{\ell3},
|\widehat{\epsilon}_{i\ell}|\leq A,\ 
|\widehat\eta_{i\ell}|\leq M
\right\},\;
\\* \widehat\omega^{(2)}_{i\ell}
&=&
\frac{
(2T)^{-1}
\mathbf 1\{
|\widehat{\epsilon}_{i\ell}+\widehat\eta_{i\ell}|\leq T
\}
}{
\widehat{f}_{\epsilon_{\ell}}(\widehat{\epsilon}_{i\ell})
},\;T=A+M=1.5M;\\
\RIWname{3}:\;\;\widehat{\mathcal{I}}^{(3)}_{\ell}
&=&
\left\{
i:Z_{i\ell}\in \mathcal D_{\ell3},
|\widehat{\epsilon}_{i\ell}+\widehat\eta_{i\ell}|\leq A,\ 
|\widehat\eta_{i\ell}|\leq M
\right\},\;\;\widehat\omega^{(3)}_{i\ell}
=
\frac{
\phi_{\widehat\sigma_{\ell}}
(\widehat{\epsilon}_{i\ell}+\widehat\eta_{i\ell})
}{
\widehat{f}_{\epsilon_{\ell}}(\widehat{\epsilon}_{i\ell})
}.
\end{eqnarray*}
\endgroup
For \RIWname{3},
$\widehat\sigma_\ell=\operatorname{MAD}(\widehat\epsilon_\ell)/
\Phi^{-1}(0.75)$ is the scale parameter of its Gaussian auxiliary density,
estimated from the source residuals in the density-estimation fold. (v) \methodrev{\methodname{OTL}: an oracle \methodname{TL-FLR} benchmark \citep{lin2024hypothesis} using the informative source set $\mathcal C_1$, with relatively small RKHS and prediction discrepancies $h * h_0$ and $0.5h\gamma_0$, respectively (Section~\ref{supp:data-settings} of the Supplement).}
(vi) \ORIWname{1}, \ORIWname{2}, and \ORIWname{3}: oracle versions of the corresponding \methodname{RIW} methods, with correctly specified weights $\omega_{i\ell}$ and selection sets $\mathcal I_\ell$.
(vii) \RIWname{hyb}: combines the three estimated \methodname{RIW} procedures separately for each loss. Let $\overline{L}_j$ and
$\mbox{SE}_j$ denote the mean and standard error of the five-fold validation losses for \ensuremath{\methodname{RIW}_j}. With $j_* = \arg\min_j\overline{L}_j$ and
$\tau_{\mathrm{agg}}=\max\{\mbox{SE}_{j_*},0.01\overline{L}_{j_*},10^{-8}\}$, the weights and estimator are
\[
w_j=
\frac{\exp\{-(\overline{L}_j-\overline{L}_{j_*})^2/(2\tau_{\mathrm{agg}}^2)\}}
{\sum_{k=1}^3\exp\{-(\overline{L}_k-\overline{L}_{j_*})^2/(2\tau_{\mathrm{agg}}^2)\}},\;(j=1,2,3),
\;\;
\widehat\beta_{\RIWname{hyb}}=\sum_{j=1}^3w_j\widehat\beta_j.
\]
With the exception of \methodname{DetectTL}, \methodname{EWATL}, and \methodname{SATL}, which are implemented using the $\ell_2$ loss as in \cite{lin2024hypothesis}, all other methods are carried out under both the quadratic ($\ell_2$) and Huber loss functions. \textcolor{black}{We use a common threshold $M_\ell=M$ across sources and set $A=M/2$ for the main comparisons.} Where applicable, tuning parameters are selected by five-fold cross-validation with common target-data folds.

The sample sizes are set to 
$n_0=200$ for the target and $n_{\ell}=600$ for each source task $\ell\in[\kappa]$. 
An independent target sample of size $n_{\mathrm{test}}=1000$ is used for
evaluation. We denote its predictors by $X_{i0}^{\mathrm{test}}$, $i=1,\ldots,n_{\mathrm{test}}$. For an estimator $(\widehat a,\widehat\beta)$, we measure prediction accuracy by {the following average prediction error (APE):}
$
\mathrm{APE}=n_{\rm test}^{-1}\sum_{i=1}^{n_{\mathrm{test}}}
\{\langle X_{i0}^{\mathrm{test}},\widehat\beta-\beta_0\rangle_2+\widehat a-a_0\}^2.
$
We summarize APE over 100 replications by its mean and standard deviation, with the median and interquartile range also reported under heavy-tailed errors. For each setting and loss, boldface marks the lowest value among non-oracle methods, and bold italics mark the lowest among oracle methods.

{\color{black}
In terms of computational cost (Table~\ref{tab:runtime-method}), $\ell_2$-\RIWname{1}, $\ell_2$-\RIWname{2}, and $\ell_2$-\RIWname{3} are uniformly faster than \methodname{DetectTL}, \methodname{EWATL}, and \methodname{SATL}. $\ell_2$-\RIWname{hyb} has a computational time of the same order as \methodname{EWATL} and \methodname{SATL}.
{The sensitivity analysis for $(A/M,M)$ (Table~\ref{tab:AM-sensitivity})
shows relatively stable performance for \RIWname{1}, \RIWname{2}, and \RIWname{3}
under both losses.}

Tables~\ref{tab:normal-bad1-beta1}--\ref{tab:normal-bad2-beta3} report means of APE under equal covariance and normal errors as $h$ varies. We consider two challenging configurations, $(|\mathcal C_1|,|\mathcal C_2|,|\mathcal C_3|)=(6,4,0)$ and $(6,0,4)$, with groups defined in Section~\ref{supp:data-settings} of the Supplement. The first includes $\mathcal C_2$ sources with a large RKHS discrepancy $2h_0$ but a prediction discrepancy $h\gamma_0$ that is small for small $h$. The second includes $\mathcal C_3$ sources with large discrepancies on both scales, $2h_0$ and $2\gamma_0$, respectively.

{These tables show that the \methodname{RIW} procedures consistently achieve the lowest mean of APE among non-oracle methods across both source configurations and the values of $h$ considered. This pattern holds across $\beta_0^{(1)}$, $\beta_0^{(2)}$, and $\beta_0^{(3)}$, corresponding to high, medium, and low SNRs, respectively (Section~\ref{supp:data-settings} of the Supplement). Specifically, \RIWname{2} exhibits a pronounced predictive advantage when the prediction discrepancy $\gamma_\ell$ is relatively small, as in the low-SNR setting $\beta_0^{(3)}$ or settings with small $h$, whereas \RIWname{1} and \RIWname{3} maintain relatively stable performance across these configurations. Through weighted aggregation, \RIWname{hyb} combines the complementary strengths of the three \methodname{RIW} procedures.}

{The excess-risk bound for the aggregated estimator of \citet{lin2024hypothesis} characterizes source--target differences through the RKHS discrepancy $h_\ell$. In contrast, the discrepancy terms in the \methodname{RIW} risk bounds involve the prediction discrepancy $\gamma_\ell$ rather than the RKHS discrepancy $h_\ell$. \methodname{RIW} also selects and weights individual observations using residuals. These features help explain the overall predictive advantage of \methodname{RIW} over the competing transfer-learning methods in these two configurations.}

{Under equal-covariance settings,
Tables~\ref{tab:goodn-beta1}--\ref{tab:goodn-beta3}
vary the size of the informative source set $\mathcal C_1$ from zero to ten,
keeping ten sources in total, with a medium value of $h$ ($h=0.6$).
When $\mathcal C_1$ is small or empty,
\RIWname{1} and \RIWname{3} remain competitive with \methodname{Target}
and outperform it in some settings.
Transfer performance improves as $|\mathcal C_1|$ increases.
Gains when $\mathcal C_1=\varnothing$ further illustrate the benefit of observation-level selection.}

{The patterns in Tables~\ref{tab:normal-bad1-beta1}--\ref{tab:goodn-beta3}
also support our theoretical analysis. The oracle excess-risk bounds for
\ORIWname{1} in Theorems~\ref{uppquadRIW} and~\ref{upponadptRIW} contain no explicit
source--target bias term, whereas the \ORIWname{2} bound retains the additional
discrepancy term $\tau^{\;\prime}$. The stable performance of the estimated
\RIWname{1} procedure is consistent with the bounds in
Theorems~\ref{estl2IWTFLR} and~\ref{estRIWTFLR}, which yield a convergence rate
no slower than the target-only rate under certain conditions, while the bound
for the estimated $\ell_2$-\RIWname{2} procedure retains the discrepancy term
$\tau^{\;\prime}$.
The close performance of \RIWname{1} and \RIWname{3} further supports robustness
to the auxiliary density choice.}

The error distributions are given in Section~\ref{supp:data-settings} of the Supplement.
{The \methodname{RIW} procedures exhibit robustness to heavy-tailed errors and retain their predictive advantages, with similar relative performance patterns across the three variants (Table~\ref{tab:simulation-representative} and Tables~\ref{tab:heavy-bad1-beta2-mean} and~\ref{tab:heavy-bad2-beta2-mean}). The \methodname{RRIW} procedures generally outperform \methodname{Target} and \methodname{Naive}. The $\ell_2$-\methodname{RIW} procedures also remain stable, as observations with extreme residual discrepancies are screened prior to the final fit.} Conclusions drawn from medians and interquartile ranges of APE (Tables~\ref{tab:heavy-bad1-beta2-robust} and~\ref{tab:heavy-bad2-beta2-robust}) are consistent with those from means and standard deviations.

{Under eigenvalue mismatch (Tables~\ref{tab:eigenvalue-beta2-c2}--\ref{tab:eigenvalue-beta2-c3}) and eigenfunction mismatch (Tables~\ref{tab:eigenfunction-beta2-c2}--\ref{tab:eigenfunction-beta2-c3}), the \methodname{RIW} procedures retain their predictive advantages over the transfer baselines, demonstrating robustness to source--target differences in covariance eigenstructure.} \ORIWname{1} and \ORIWname{3} remain the most dependable oracle benchmarks.

{Overall, these experiments demonstrate the predictive advantages of the \methodname{RIW} procedures across diverse settings, particularly the low APE and stability achieved by \RIWname{hyb}.}
}
}

\afterpage{%
\clearpage
\begin{simulationtablepage}
\begin{table}[!p]
\centering
\makebox[\linewidth][c]{%
\begin{minipage}{430pt}
\captionsetup{font=simcaption,labelfont=bf,skip=5pt,
  justification=raggedright,singlelinecheck=false}
\caption{Mean APE under equal covariance for $\beta_0^{(2)}$ {when}  $(|\mathcal C_1|,|\mathcal C_2|,|\mathcal C_3|)=(6,0,4)$, with $N(0,1)$, $t_2$, and c-$\chi^2$ errors.}
\label{tab:simulation-representative}
\fontsize{9.5}{11}\selectfont
\setlength{\tabcolsep}{2pt}
\renewcommand{\arraystretch}{1.65}
\begin{tabular*}{\linewidth}{@{}l@{\hspace{5pt}}l@{\hspace{5pt}\extracolsep{\fill}}ccc@{\hspace{6pt}}ccc@{\hspace{6pt}}ccc@{}}
\toprule
 & & \multicolumn{3}{c}{Normal} & \multicolumn{3}{c}{$t_2$} & \multicolumn{3}{c}{c-$\chi^2$} \\
\cmidrule(lr){3-5}\cmidrule(lr){6-8}\cmidrule(l){9-11}
Loss & Method & $h=0.2$ & $h=0.6$ & $h=1$ & $h=0.2$ & $h=0.6$ & $h=1$ & $h=0.2$ & $h=0.6$ & $h=1$ \\
\midrule
\multirow[c]{13}{*}{$\ell_2$} & \methodname{Target} & \simresult{0.0318}{(0.0195)} & \simresult{0.0318}{(0.0195)} & \simresult{0.0318}{(0.0195)} & \simresult{0.1856}{(0.2690)} & \simresult{0.1856}{(0.2690)} & \simresult{0.1856}{(0.2690)} & \simresult{0.1388}{(0.1237)} & \simresult{0.1388}{(0.1237)} & \simresult{0.1388}{(0.1237)} \\
 & \methodname{Naive} & \simresult{0.0298}{(0.0209)} & \simresult{0.0310}{(0.0215)} & \simresult{0.0311}{(0.0212)} & \simresult{0.1982}{(0.2577)} & \simresult{0.2056}{(0.2581)} & \simresult{0.2132}{(0.2599)} & \simresult{0.1502}{(0.1266)} & \simresult{0.1589}{(0.1285)} & \simresult{0.1670}{(0.1312)} \\
 & \methodname{DetectTL} & \simresult{0.0320}{(0.0202)} & \simresult{0.0318}{(0.0195)} & \simresult{0.0318}{(0.0195)} & \simresult{0.1821}{(0.2541)} & \simresult{0.1863}{(0.2545)} & \simresult{0.1825}{(0.2506)} & \simresult{0.1380}{(0.1266)} & \simresult{0.1433}{(0.1263)} & \simresult{0.1388}{(0.1237)} \\
 & \methodname{EWATL} & \simresult{0.0333}{(0.0243)} & \simresult{0.0371}{(0.0252)} & \simresult{0.0384}{(0.0249)} & \simresult{0.2048}{(0.2426)} & \simresult{0.2193}{(0.2419)} & \simresult{0.2316}{(0.2427)} & \simresult{0.1592}{(0.1349)} & \simresult{0.1786}{(0.1400)} & \simresult{0.1947}{(0.1458)} \\
 & \methodname{SATL} & \simresult{0.0345}{(0.0236)} & \simresult{0.0365}{(0.0245)} & \simresult{0.0374}{(0.0247)} & \simresult{0.1790}{(0.1943)} & \simresult{0.1860}{(0.1926)} & \simresult{0.1897}{(0.1890)} & \simresult{0.1545}{(0.1191)} & \simresult{0.1607}{(0.1240)} & \simresult{0.1694}{(0.1252)} \\
 & \RIWname{1} & \simresult{0.0253}{(0.0168)} & \simresult{0.0282}{(0.0188)} & \simresult{0.0301}{(0.0209)} & \simresult{0.1336}{(0.1605)} & \simresult{0.1499}{(0.1836)} & \simresult{0.1558}{(0.1741)} & \simresult{0.1199}{(0.0801)} & \simresult{0.1293}{(0.0868)} & \simresult{0.1290}{(0.0850)} \\
 & \RIWname{2} & \simresult{0.0236}{(0.0133)} & \simresult{0.0303}{(0.0212)} & \simresult{0.0285}{(0.0186)} & \bestestinline{\simresult{0.1097}{(0.1818)}} & \simresult{0.1663}{(0.2085)} & \simresult{0.1838}{(0.2506)} & \bestestinline{\simresult{0.0839}{(0.0654)}} & \simresult{0.1335}{(0.0848)} & \simresult{0.1407}{(0.1059)} \\
 & \RIWname{3} & \simresult{0.0254}{(0.0168)} & \simresult{0.0276}{(0.0179)} & \simresult{0.0301}{(0.0211)} & \simresult{0.1315}{(0.1585)} & \simresult{0.1477}{(0.1802)} & \bestestinline{\simresult{0.1556}{(0.1814)}} & \simresult{0.1186}{(0.0801)} & \simresult{0.1272}{(0.0854)} & \simresult{0.1294}{(0.0853)} \\
 & \RIWname{hyb} & \bestestinline{\simresult{0.0217}{(0.0145)}} & \bestestinline{\simresult{0.0263}{(0.0177)}} & \bestestinline{\simresult{0.0277}{(0.0192)}} & \simresult{0.1175}{(0.1616)} & \bestestinline{\simresult{0.1464}{(0.1830)}} & \simresult{0.1557}{(0.1797)} & \simresult{0.0980}{(0.0694)} & \bestestinline{\simresult{0.1193}{(0.0809)}} & \bestestinline{\simresult{0.1269}{(0.0846)}} \\
 & \ORIWname{1} & \bestoracleinline{\simresult{0.0038}{(0.0026)}} & \bestoracleinline{\simresult{0.0068}{(0.0079)}} & \bestoracleinline{\simresult{0.0086}{(0.0094)}} & \bestoracleinline{\simresult{0.0142}{(0.0223)}} & \bestoracleinline{\simresult{0.0223}{(0.0452)}} & \bestoracleinline{\simresult{0.0288}{(0.0566)}} & \simresult{0.0241}{(0.0304)} & \simresult{0.0317}{(0.0537)} & \simresult{0.0379}{(0.0641)} \\
 & \ORIWname{2} & \simresult{0.0289}{(0.0081)} & \simresult{0.0235}{(0.0129)} & \simresult{0.0120}{(0.0121)} & \simresult{0.0547}{(0.0529)} & \simresult{0.0820}{(0.1183)} & \simresult{0.0757}{(0.1255)} & \simresult{0.0475}{(0.0334)} & \simresult{0.0630}{(0.0766)} & \simresult{0.0513}{(0.0591)} \\
 & \ORIWname{3} & \bestoracleinline{\simresult{0.0038}{(0.0026)}} & \bestoracleinline{\simresult{0.0068}{(0.0079)}} & \bestoracleinline{\simresult{0.0086}{(0.0094)}} & \simresult{0.0152}{(0.0236)} & \simresult{0.0236}{(0.0475)} & \simresult{0.0294}{(0.0574)} & \bestoracleinline{\simresult{0.0201}{(0.0238)}} & \bestoracleinline{\simresult{0.0283}{(0.0457)}} & \bestoracleinline{\simresult{0.0356}{(0.0587)}} \\
 & \methodname{OTL} & \simresult{0.0219}{(0.0193)} & \simresult{0.0263}{(0.0194)} & \simresult{0.0284}{(0.0191)} & \simresult{0.1758}{(0.2578)} & \simresult{0.1859}{(0.2544)} & \simresult{0.2058}{(0.2589)} & \simresult{0.1266}{(0.1158)} & \simresult{0.1394}{(0.1162)} & \simresult{0.1587}{(0.1203)} \\
\midrule
\multirow[c]{10}{*}{Huber} & \methodname{Target} & \simresult{0.0323}{(0.0195)} & \simresult{0.0323}{(0.0195)} & \simresult{0.0323}{(0.0195)} & \simresult{0.0743}{(0.0693)} & \simresult{0.0743}{(0.0693)} & \simresult{0.0743}{(0.0693)} & \simresult{0.1350}{(0.1069)} & \simresult{0.1350}{(0.1069)} & \simresult{0.1350}{(0.1069)} \\
 & \methodname{Naive} & \simresult{0.0306}{(0.0211)} & \simresult{0.0319}{(0.0217)} & \simresult{0.0319}{(0.0214)} & \simresult{0.0806}{(0.0634)} & \simresult{0.0804}{(0.0631)} & \simresult{0.0837}{(0.0650)} & \simresult{0.1436}{(0.1052)} & \simresult{0.1505}{(0.1064)} & \simresult{0.1558}{(0.1068)} \\
 & \RIWname{1} & \simresult{0.0259}{(0.0173)} & \simresult{0.0296}{(0.0194)} & \simresult{0.0298}{(0.0206)} & \simresult{0.0592}{(0.0407)} & \simresult{0.0666}{(0.0409)} & \simresult{0.0722}{(0.0451)} & \simresult{0.1163}{(0.0749)} & \simresult{0.1271}{(0.0854)} & \simresult{0.1298}{(0.0801)} \\
 & \RIWname{2} & \simresult{0.0243}{(0.0128)} & \simresult{0.0318}{(0.0206)} & \simresult{0.0295}{(0.0204)} & \simresult{0.0718}{(0.0812)} & \simresult{0.0929}{(0.0880)} & \simresult{0.0839}{(0.0642)} & \bestestinline{\simresult{0.0826}{(0.0650)}} & \simresult{0.1319}{(0.0838)} & \simresult{0.1411}{(0.0991)} \\
 & \RIWname{3} & \simresult{0.0260}{(0.0172)} & \simresult{0.0290}{(0.0189)} & \simresult{0.0301}{(0.0218)} & \simresult{0.0585}{(0.0386)} & \bestestinline{\simresult{0.0649}{(0.0395)}} & \simresult{0.0711}{(0.0448)} & \simresult{0.1129}{(0.0744)} & \simresult{0.1253}{(0.0830)} & \simresult{0.1288}{(0.0806)} \\
 & \RIWname{hyb} & \bestestinline{\simresult{0.0224}{(0.0149)}} & \bestestinline{\simresult{0.0276}{(0.0181)}} & \bestestinline{\simresult{0.0280}{(0.0202)}} & \bestestinline{\simresult{0.0547}{(0.0360)}} & \simresult{0.0665}{(0.0390)} & \bestestinline{\simresult{0.0707}{(0.0439)}} & \simresult{0.0952}{(0.0664)} & \bestestinline{\simresult{0.1183}{(0.0783)}} & \bestestinline{\simresult{0.1245}{(0.0802)}} \\
 & \ORIWname{1} & \bestoracleinline{\simresult{0.0039}{(0.0027)}} & \bestoracleinline{\simresult{0.0070}{(0.0077)}} & \bestoracleinline{\simresult{0.0088}{(0.0095)}} & \bestoracleinline{\simresult{0.0072}{(0.0061)}} & \bestoracleinline{\simresult{0.0156}{(0.0183)}} & \bestoracleinline{\simresult{0.0220}{(0.0294)}} & \simresult{0.0252}{(0.0303)} & \simresult{0.0428}{(0.0621)} & \simresult{0.0484}{(0.0763)} \\
 & \ORIWname{2} & \simresult{0.0292}{(0.0082)} & \simresult{0.0236}{(0.0134)} & \simresult{0.0124}{(0.0123)} & \simresult{0.0471}{(0.0303)} & \simresult{0.0552}{(0.0749)} & \simresult{0.0348}{(0.0433)} & \simresult{0.0492}{(0.0327)} & \simresult{0.0615}{(0.0657)} & \simresult{0.0475}{(0.0539)} \\
 & \ORIWname{3} & \bestoracleinline{\simresult{0.0039}{(0.0027)}} & \bestoracleinline{\simresult{0.0070}{(0.0077)}} & \bestoracleinline{\simresult{0.0088}{(0.0095)}} & \simresult{0.0079}{(0.0066)} & \simresult{0.0164}{(0.0192)} & \simresult{0.0225}{(0.0308)} & \bestoracleinline{\simresult{0.0200}{(0.0229)}} & \bestoracleinline{\simresult{0.0413}{(0.0527)}} & \bestoracleinline{\simresult{0.0452}{(0.0685)}} \\
 & \methodname{OTL} & \simresult{0.0232}{(0.0197)} & \simresult{0.0272}{(0.0199)} & \simresult{0.0288}{(0.0196)} & \simresult{0.0639}{(0.0690)} & \simresult{0.0738}{(0.0708)} & \simresult{0.0798}{(0.0708)} & \simresult{0.1228}{(0.1061)} & \simresult{0.1354}{(0.1036)} & \simresult{0.1530}{(0.1056)} \\
\bottomrule
\end{tabular*}
\par\vspace{6pt}
{\fontsize{8.5}{10.2}\selectfont\raggedright
Results with standard deviations are reported in
Tables~\ref{tab:normal-bad2-beta2} and~\ref{tab:heavy-bad2-beta2-mean}
of the Supplement.\par}
\end{minipage}}
\end{table}
\end{simulationtablepage}
\fontsize{12}{14pt plus.8pt minus .6pt}\selectfont
}

{\color{black}
\section{Real Data Analysis}
\label{realdata}

We use hourly PM$_{2.5}$ data from the China National Environmental Monitoring Center network, cleaned and harmonized by \cite{silver2025}, covering January 2020--December 2024. Excluding control sites leaves 101 stations in 11 cities (Table~\ref{tab:real-pm-cities}). The adverse health effects of fine-particulate pollution \citep{pope2009fine} motivate forecasting next-day maximum PM$_{2.5}$ concentrations.

For city $\ell$ and day $d$, $X_{d,\ell}(t_j)$ comprises 24 citywide hourly PM$_{2.5}$ means, and $y_{d,\ell}$ is the maximum concentration on day $d+1$. Each city is the target in turn, with the other ten as sources. Let $d_q$ be the first day of test month $q$. Using 180-day target and 360-day source training windows, we define
\begingroup
\allowdisplaybreaks[4]
\begin{align*}
\mathcal D^{\mathrm{tr}}_{\ell q}
 &=\{(X_{d,\ell},y_{d,\ell}): d_q-180\le d,\ d+1<d_q\},\\
\mathcal D^{\mathrm{te}}_{\ell q}
 &=\{(X_{d,\ell},y_{d,\ell}): d_q\le d,\ d+1<d_{q+1}\},\\
\mathcal D^{\mathrm{src}}_{kq}
 &=\{(X_{d,k},y_{d,k}): d_q-360\le d,\ d+1<d_q\},\quad k\ne\ell.
\end{align*}
\endgroup
Test months run from January 2021 through December 2024. We compare the non-oracle methods in Section~\ref{simulation} and adapt their tuning strategies to the real-data setting. All three \methodname{RIW} procedures use twice the automatic HPI bandwidth. Each rolling-origin validation fit uses only $(X,y)$ pairs with responses observed before the validation block. Preprocessing and validation details are given in Section~\ref{supp:real-data-results} of the Supplement.

For target city $\ell$ and month $q$, method $m$ gives predictions
$\widehat y_{d,\ell}^{(m)}$ with prediction error
\[
\operatorname{PE}_m(\ell,q)=
\frac{1}{\left|\mathcal D_{\ell q}^{\mathrm{te}}\right|}
\sum_{(X_{d,\ell},y_{d,\ell})\in\mathcal D_{\ell q}^{\mathrm{te}}}
\left(y_{d,\ell}-\widehat y_{d,\ell}^{(m)}\right)^2.
\]
Within each city, we report the mean of monthly {relative prediction errors} $\operatorname{PE}_m(\ell,q)/\operatorname{PE}_{\mathrm{\methodname{Target}}\text{-}\ell_2}(\ell,q)$ over 48 test months. Table~\ref{tab:real-pm-relative} reports PM$_{2.5}$ results. The Supplement reports paired RMSE comparisons and mean RMSEs (standard deviations) in Tables~\ref{tab:real-pm-paired} and~\ref{tab:real-pm-absolute}, respectively. We repeat the analysis with daily city-mean NO$_2$, O$_3$, SO$_2$, and CO profiles, keeping the same response. Tables~\ref{tab:real-no2-relative}--\ref{tab:real-co-absolute} summarize the corresponding relative errors, paired RMSE comparisons, and mean RMSEs.

\begin{table}[!p]
\centering
\makebox[\linewidth][c]{%
\begin{minipage}{\linewidth}
\renewcommand{\baselinestretch}{1}\fontsize{10.5}{12.6}\selectfont
\color{black}
\captionsetup{font=realcaption,labelfont=bf,skip=5pt,
  justification=raggedright,singlelinecheck=false}
\fontsize{10}{11.5}\selectfont
\renewcommand{\arraystretch}{1.1}
\setlength{\tabcolsep}{1.5pt}
\setlength{\aboverulesep}{2pt}
\setlength{\belowrulesep}{3pt}
\caption{Mean monthly 
$\operatorname{PE}/
\operatorname{PE}_{\mathrm{\methodname{Target}}\text{-}\ell_2}$ with PM$_{2.5}$
being the predictor within each target city. Smaller values indicate better prediction.}
\label{tab:real-pm-relative}
\begin{tabular*}{\textwidth}{@{\extracolsep{\fill}}ll*{9}{c}@{}}
\toprule
City & Loss & \methodname{Target} & \methodname{Naive} & \methodname{DetectTL} & \methodname{EWATL} & \methodname{SATL} & \RIWname{1} & \RIWname{2} & \RIWname{3} & \RIWname{hyb} \\
\midrule
BJ & $\ell_2$ & \simresult{1.000}{(0.000)} & \simresult{0.973}{(0.058)} & \simresult{0.978}{(0.057)} & \simresult{1.122}{(0.241)} & \simresult{1.118}{(0.244)} & \simresult{0.913}{(0.109)} & \simresult{0.874}{(0.197)} & \simresult{0.901}{(0.116)} & \simresult{\textbf{0.873}}{(0.138)} \\
\noalign{\vskip 5pt}
& Huber & \simresult{0.957}{(0.154)} & \simresult{0.937}{(0.162)} & -- & -- & -- & \simresult{0.913}{(0.171)} & \simresult{\textbf{0.882}}{(0.235)} & \simresult{0.918}{(0.180)} & \simresult{0.885}{(0.189)} \\
\noalign{\vskip 9pt}
TJ & $\ell_2$ & \simresult{1.000}{(0.000)} & \simresult{0.991}{(0.068)} & \simresult{0.998}{(0.066)} & \simresult{1.101}{(0.235)} & \simresult{1.111}{(0.241)} & \simresult{0.879}{(0.144)} & \simresult{\textbf{0.792}}{(0.221)} & \simresult{0.868}{(0.153)} & \simresult{0.809}{(0.178)} \\
\noalign{\vskip 5pt}
& Huber & \simresult{0.906}{(0.176)} & \simresult{0.893}{(0.177)} & -- & -- & -- & \simresult{0.861}{(0.213)} & \simresult{\textbf{0.796}}{(0.237)} & \simresult{0.858}{(0.215)} & \simresult{0.804}{(0.203)} \\
\noalign{\vskip 9pt}
SJZ & $\ell_2$ & \simresult{1.000}{(0.000)} & \simresult{1.008}{(0.076)} & \simresult{1.001}{(0.065)} & \simresult{1.052}{(0.192)} & \simresult{1.048}{(0.193)} & \simresult{0.921}{(0.117)} & \simresult{\textbf{0.865}}{(0.173)} & \simresult{0.917}{(0.112)} & \simresult{0.881}{(0.124)} \\
\noalign{\vskip 5pt}
& Huber & \simresult{0.935}{(0.165)} & \simresult{0.938}{(0.166)} & -- & -- & -- & \simresult{0.894}{(0.186)} & \simresult{0.855}{(0.202)} & \simresult{0.877}{(0.187)} & \simresult{\textbf{0.852}}{(0.185)} \\
\noalign{\vskip 9pt}
SH & $\ell_2$ & \simresult{1.000}{(0.000)} & \simresult{0.981}{(0.057)} & \simresult{0.985}{(0.046)} & \simresult{1.059}{(0.201)} & \simresult{1.056}{(0.202)} & \simresult{0.929}{(0.104)} & \simresult{\textbf{0.864}}{(0.148)} & \simresult{0.931}{(0.116)} & \simresult{0.892}{(0.120)} \\
\noalign{\vskip 5pt}
& Huber & \simresult{0.936}{(0.137)} & \simresult{0.915}{(0.124)} & -- & -- & -- & \simresult{0.894}{(0.153)} & \simresult{\textbf{0.863}}{(0.169)} & \simresult{0.896}{(0.155)} & \simresult{0.870}{(0.150)} \\
\noalign{\vskip 9pt}
NJ & $\ell_2$ & \simresult{1.000}{(0.000)} & \simresult{0.978}{(0.065)} & \simresult{0.989}{(0.057)} & \simresult{1.085}{(0.217)} & \simresult{1.087}{(0.219)} & \simresult{0.893}{(0.087)} & \simresult{\textbf{0.848}}{(0.135)} & \simresult{0.890}{(0.084)} & \simresult{0.862}{(0.095)} \\
\noalign{\vskip 5pt}
& Huber & \simresult{0.924}{(0.147)} & \simresult{0.898}{(0.133)} & -- & -- & -- & \simresult{0.858}{(0.132)} & \simresult{\textbf{0.833}}{(0.181)} & \simresult{0.848}{(0.128)} & \simresult{0.835}{(0.149)} \\
\noalign{\vskip 9pt}
HZ & $\ell_2$ & \simresult{1.000}{(0.000)} & \simresult{0.985}{(0.066)} & \simresult{0.982}{(0.075)} & \simresult{1.038}{(0.144)} & \simresult{1.040}{(0.142)} & \simresult{0.903}{(0.096)} & \simresult{\textbf{0.873}}{(0.141)} & \simresult{0.900}{(0.092)} & \simresult{0.878}{(0.103)} \\
\noalign{\vskip 5pt}
& Huber & \simresult{0.933}{(0.144)} & \simresult{0.907}{(0.149)} & -- & -- & -- & \simresult{0.877}{(0.139)} & \simresult{\textbf{0.844}}{(0.165)} & \simresult{0.874}{(0.136)} & \simresult{0.846}{(0.131)} \\
\noalign{\vskip 9pt}
WH & $\ell_2$ & \simresult{1.000}{(0.000)} & \simresult{1.009}{(0.070)} & \simresult{1.009}{(0.068)} & \simresult{1.064}{(0.173)} & \simresult{1.052}{(0.185)} & \simresult{0.852}{(0.136)} & \simresult{0.846}{(0.175)} & \simresult{0.859}{(0.139)} & \simresult{\textbf{0.838}}{(0.139)} \\
\noalign{\vskip 5pt}
& Huber & \simresult{0.893}{(0.173)} & \simresult{0.888}{(0.172)} & -- & -- & -- & \simresult{0.832}{(0.181)} & \simresult{0.822}{(0.188)} & \simresult{0.837}{(0.175)} & \simresult{\textbf{0.815}}{(0.171)} \\
\noalign{\vskip 9pt}
CS & $\ell_2$ & \simresult{1.000}{(0.000)} & \simresult{0.982}{(0.062)} & \simresult{0.977}{(0.049)} & \simresult{1.181}{(0.361)} & \simresult{1.184}{(0.360)} & \simresult{0.879}{(0.126)} & \simresult{\textbf{0.853}}{(0.166)} & \simresult{0.880}{(0.136)} & \simresult{0.860}{(0.135)} \\
\noalign{\vskip 5pt}
& Huber & \simresult{0.851}{(0.158)} & \simresult{0.825}{(0.178)} & -- & -- & -- & \simresult{0.820}{(0.175)} & \simresult{0.842}{(0.211)} & \simresult{\textbf{0.814}}{(0.175)} & \simresult{0.816}{(0.172)} \\
\noalign{\vskip 9pt}
GZ & $\ell_2$ & \simresult{1.000}{(0.000)} & \simresult{0.952}{(0.068)} & \simresult{0.994}{(0.053)} & \simresult{1.011}{(0.126)} & \simresult{1.003}{(0.121)} & \simresult{\textbf{0.906}}{(0.114)} & \simresult{0.985}{(0.171)} & \simresult{0.916}{(0.134)} & \simresult{0.925}{(0.129)} \\
\noalign{\vskip 5pt}
& Huber & \simresult{0.993}{(0.107)} & \simresult{0.935}{(0.105)} & -- & -- & -- & \simresult{\textbf{0.909}}{(0.129)} & \simresult{0.938}{(0.143)} & \simresult{0.910}{(0.130)} & \simresult{0.910}{(0.124)} \\
\noalign{\vskip 9pt}
SZ & $\ell_2$ & \simresult{1.000}{(0.000)} & \simresult{0.964}{(0.083)} & \simresult{0.996}{(0.045)} & \simresult{1.022}{(0.139)} & \simresult{1.025}{(0.134)} & \simresult{\textbf{0.963}}{(0.135)} & \simresult{1.031}{(0.246)} & \simresult{0.966}{(0.142)} & \simresult{0.972}{(0.160)} \\
\noalign{\vskip 5pt}
& Huber & \simresult{0.947}{(0.130)} & \simresult{\textbf{0.917}}{(0.146)} & -- & -- & -- & \simresult{0.919}{(0.146)} & \simresult{0.981}{(0.156)} & \simresult{0.922}{(0.151)} & \simresult{0.933}{(0.145)} \\
\noalign{\vskip 9pt}
CD & $\ell_2$ & \simresult{1.000}{(0.000)} & \simresult{1.016}{(0.095)} & \simresult{1.008}{(0.048)} & \simresult{1.075}{(0.211)} & \simresult{1.065}{(0.192)} & \simresult{0.946}{(0.113)} & \simresult{0.928}{(0.170)} & \simresult{0.950}{(0.113)} & \simresult{\textbf{0.921}}{(0.117)} \\
\noalign{\vskip 5pt}
& Huber & \simresult{0.972}{(0.076)} & \simresult{0.999}{(0.118)} & -- & -- & -- & \simresult{0.921}{(0.137)} & \simresult{0.919}{(0.180)} & \simresult{0.920}{(0.138)} & \simresult{\textbf{0.903}}{(0.137)} \\
\noalign{\vskip 1pt}
\bottomrule
\end{tabular*}
\par\vspace{4pt}
{\fontsize{8.5}{10.2}\selectfont\raggedright
Results with standard deviations are reported in
Table~\ref{tab:real-pm-relative-sd} of the Supplement.\par
BJ: Beijing; TJ: Tianjin; SJZ: Shijiazhuang; SH: Shanghai; NJ: Nanjing;
HZ: Hangzhou; WH: Wuhan; CS: Changsha; GZ: Guangzhou; SZ: Shenzhen;
CD: Chengdu.\par}
\end{minipage}}
\end{table}

{Overall, the \methodname{RIW} procedures achieve the best predictive performance across cities, as shown in Table~\ref{tab:real-pm-relative} and Tables~\ref{tab:real-pm-paired}--\ref{tab:real-pm-absolute}.
Reductions are pronounced in three regional groups: Beijing, Tianjin, and Shijiazhuang; Shanghai, Nanjing, and Hangzhou; and Wuhan and Changsha.
Geographic proximity may imply related intraday pollution patterns and greater source-domain compatibility.
\RIWname{2} improves predictions in most cities and performs particularly well in several cities within these groups.
\RIWname{1} and \RIWname{3} exhibit similar and stable predictive performance, consistently achieving mean relative prediction errors below \methodname{Target} in every city under both losses.
By combining the strengths of the three \methodname{RIW} procedures, \RIWname{hyb} achieves consistently low prediction errors and stable performance across cities under both losses, outperforming the competing transfer methods overall.}
Compared with quadratic fitting, Huber fitting further reduces the cross-city average relative prediction error and RMSE of each \methodname{RIW} procedure. This may reflect its reduced sensitivity to extreme pollution concentrations.

{The \methodname{RIW} procedures also deliver clear predictive gains when NO$_2$, O$_3$, SO$_2$, and CO profiles are used to predict next-day maximum PM$_{2.5}$ concentration (Tables~\ref{tab:real-no2-relative}--\ref{tab:real-co-absolute}).}
The mean relative-error reductions for \RIWname{hyb} are greatest with PM$_{2.5}$ and O$_3$ predictors.
{The mean RMSEs and paired comparisons further support these gains across cities and test months.}\label{realdata:discussion-end}}

\section*{Supplementary Material}
\textcolor{black}{The Supplement appended below contains data settings and additional numerical results.}
\par
\color{black}
\section*{Acknowledgements}
Luo and Zhang are the co-corresponding authors. Luo's work was supported by the National Natural Science Foundation of China (Grant No. 12571310). We thank the Co-Editor, Associate Editor, and two reviewers for their constructive comments and suggestions, which  improve the article greatly.
\par

\color{black}
\bibhang=1.7pc
\bibsep=2pt
\fontsize{9}{14pt plus.8pt minus .6pt}\selectfont
\renewcommand\bibname{\large \bf References}
\expandafter\ifx\csname
natexlab\endcsname\relax\def\natexlab#1{#1}\fi
\expandafter\ifx\csname url\endcsname\relax
  \def\url#1{\texttt{#1}}\fi
\expandafter\ifx\csname urlprefix\endcsname\relax\def\urlprefix{URL}\fi

\input{supplement}

\begin{thebibliography}{}

\bibitem[\protect\citeauthoryear{Aghbalou and Staerman}{Aghbalou and
  Staerman}{2023}]{aghbalou2023hypothesis}
Aghbalou, A. and Staerman, G. (2023).
\newblock Hypothesis transfer learning with surrogate classification losses:
  Generalization bounds through algorithmic stability.
\newblock In {\em Proceedings of the 40th International Conference on Machine
  Learning}, {\em Proceedings of Machine Learning Research}~{\bf 202},
  280--303. PMLR.

\bibitem[\protect\citeauthoryear{Cai and Hall}{Cai and Hall}{2006}]{Cai2006}
Cai, T.~T. and Hall, P. (2006).
\newblock Prediction in functional linear regression.
\newblock {\em Ann. Statist.\/}~{\bf 34}, 2159--2179.

\bibitem[\protect\citeauthoryear{Cai and Yuan}{Cai and
  Yuan}{2012}]{cai2012Minimax}
Cai, T.~T. and Yuan, M. (2012).
\newblock Minimax and adaptive prediction for functional linear regression.
\newblock {\em J. Amer. Statist. Assoc.\/}~{\bf 107}, 1201--1216.

\bibitem[\protect\citeauthoryear{Ferraty and Vieu}{Ferraty and
  Vieu}{2006}]{Ferraty2006}
Ferraty, F. and Vieu, P. (2006).
\newblock {\em Nonparametric Functional Data Analysis: Theory and Practice}.
\newblock Springer, New York.

\bibitem[\protect\citeauthoryear{Hall and Horowitz}{Hall and
  Horowitz}{2007}]{Hall2007}
Hall, P. and Horowitz, J.~L. (2007).
\newblock Methodology and convergence rates for functional linear regression.
\newblock {\em Ann. Statist.\/}~{\bf 35}, 70--91.

\bibitem[\protect\citeauthoryear{Hsing and Eubank}{Hsing and
  Eubank}{2015}]{Hsing2015}
Hsing, T. and Eubank, R. (2015).
\newblock {\em Theoretical Foundations of Functional Data Analysis, with an
  Introduction to Linear Operators}.
\newblock Wiley, Chichester.

\bibitem[\protect\citeauthoryear{Hu and Lin}{Hu and Lin}{2025}]{hu2025transfer}
Hu, X. and Lin, Z. (2025).
\newblock Transfer learning meets functional linear regression: No negative
  transfer under posterior drift.
\newblock In {\em Proceedings of the {AAAI} Conference on Artificial
  Intelligence}, {\bf 39}, 17351--17358. {AAAI} Press, Washington, DC.

\bibitem[\protect\citeauthoryear{Huber}{Huber}{1964}]{Huber1964}
Huber, P.~J. (1964).
\newblock Robust estimation of a location parameter.
\newblock {\em Ann. Math. Statist.\/}~{\bf 35}, 73--101.

\bibitem[\protect\citeauthoryear{Huber and Ronchetti}{Huber and
  Ronchetti}{2009}]{Huber1981}
Huber, P.~J. and Ronchetti, E.~M. (2009).
\newblock {\em Robust Statistics}. 2nd Edition.
\newblock Wiley, Hoboken.

\bibitem[\protect\citeauthoryear{Jiao and McKeague}{Jiao and
  McKeague}{2025}]{jiao2025coefficient}
Jiao, S. and McKeague, I.~W. (2025).
\newblock Coefficient shape transfer learning for functional linear regression.
\newblock arXiv preprint arXiv:2506.11367v4.

\bibitem[\protect\citeauthoryear{Kokoszka and Reimherr}{Kokoszka and
  Reimherr}{2017}]{Kokoszka2017}
Kokoszka, P. and Reimherr, M. (2017).
\newblock {\em Introduction to Functional Data Analysis}.
\newblock CRC Press, Boca Raton.

\bibitem[\protect\citeauthoryear{Kuzborskij and Orabona}{Kuzborskij and
  Orabona}{2013}]{kuzborskij2013stability}
Kuzborskij, I. and Orabona, F. (2013).
\newblock Stability and hypothesis transfer learning.
\newblock In {\em Proceedings of the 30th International Conference on Machine
  Learning}, {\em Proceedings of Machine Learning Research}~{\bf 28}, 942--950.
  PMLR.

\bibitem[\protect\citeauthoryear{Li, Cai, and Li}{Li, Cai and
  Li}{2022}]{li2022transfer}
Li, S., Cai, T.~T. and Li, H. (2022).
\newblock Transfer learning for high-dimensional linear regression: Prediction,
  estimation and minimax optimality.
\newblock {\em J. R. Stat. Soc. Ser. B Stat. Methodol.\/}~{\bf 84}, 149--173.

\bibitem[\protect\citeauthoryear{Lin and Reimherr}{Lin and
  Reimherr}{2024}]{lin2024hypothesis}
Lin, H. and Reimherr, M. (2024).
\newblock On hypothesis transfer learning of functional linear models.
\newblock In {\em Proceedings of the 41st International Conference on Machine
  Learning}, {\em Proceedings of Machine Learning Research}~{\bf 235},
  30252--30285. PMLR.

\bibitem[\protect\citeauthoryear{Maronna, Martin, Yohai, and
  Salibi{\'a}n-Barrera}{Maronna et~al.}{2019}]{Maronna2006}
Maronna, R.~A., Martin, R.~D., Yohai, V.~J. and Salibi{\'a}n-Barrera, M.
  (2019).
\newblock {\em Robust Statistics: Theory and Methods (with {R})}. 2nd Edition.
\newblock Wiley, Hoboken.

\bibitem[\protect\citeauthoryear{Orabona, Castellini, Caputo, Fiorilla, and
  Sandini}{Orabona et~al.}{2009}]{orabona2009model}
Orabona, F., Castellini, C., Caputo, B., Fiorilla, A.~E. and Sandini, G.
  (2009).
\newblock Model adaptation with least-squares {SVM} for adaptive hand
  prosthetics.
\newblock In {\em Proceedings of the 2009 {IEEE} International Conference on
  Robotics and Automation}, 2897--2903. IEEE.

\bibitem[\protect\citeauthoryear{Peng, Liu, and Lian}{Peng, Liu and
  Lian}{2026}]{peng2024functional}
Peng, L., Liu, X. and Lian, H. (2026).
\newblock Functional adaptive {Huber} linear regression.
\newblock {\em SIAM J. Math. Data Sci.\/}~{\bf 8}, 1000--1028.

\bibitem[\protect\citeauthoryear{Pope, Ezzati, and Dockery}{Pope, Ezzati and
  Dockery}{2009}]{pope2009fine}
Pope, C.~A., III, Ezzati, M. and Dockery, D.~W. (2009).
\newblock Fine-particulate air pollution and life expectancy in the {United
  States}.
\newblock {\em N. Engl. J. Med.\/}~{\bf 360}, 376--386.

\bibitem[\protect\citeauthoryear{Ramsay and Silverman}{Ramsay and
  Silverman}{2005}]{Ramsay2005}
Ramsay, J.~O. and Silverman, B.~W. (2005).
\newblock {\em Functional Data Analysis}. 2nd Edition.
\newblock Springer, New York.

\bibitem[\protect\citeauthoryear{Rousseeuw and Leroy}{Rousseeuw and
  Leroy}{1987}]{Rousseeuw2005}
Rousseeuw, P.~J. and Leroy, A.~M. (1987).
\newblock {\em Robust Regression and Outlier Detection}.
\newblock Wiley, New York.

\bibitem[\protect\citeauthoryear{Silver, Chen, Reddington, and Arnold}{Silver
  et~al.}{2025}]{silver2025}
Silver, B., Chen, Y., Reddington, C. and Arnold, S.~R. (2025).
\newblock Data repository for ``{A} decade of {China}'s air quality monitoring
  data suggests health impacts are no longer declining''.
\newblock Figshare, Version 1.
\newblock doi:10.6084/m9.figshare.25689477.v1.

\bibitem[\protect\citeauthoryear{Sun, Zhou, and Fan}{Sun, Zhou and
  Fan}{2020}]{Sun2020}
Sun, Q., Zhou, W.-X. and Fan, J. (2020).
\newblock Adaptive {Huber} regression.
\newblock {\em J. Amer. Statist. Assoc.\/}~{\bf 115}, 254--265.

\bibitem[\protect\citeauthoryear{Tian and Feng}{Tian and
  Feng}{2023}]{tian2023transfer}
Tian, Y. and Feng, Y. (2023).
\newblock Transfer learning under high-dimensional generalized linear models.
\newblock {\em J. Amer. Statist. Assoc.\/}~{\bf 118}, 2684--2697.

\bibitem[\protect\citeauthoryear{Yao, M{\"u}ller, and Wang}{Yao, M{\"u}ller and
  Wang}{2005}]{Yao2005}
Yao, F., M{\"u}ller, H.-G. and Wang, J.-L. (2005).
\newblock Functional linear regression analysis for longitudinal data.
\newblock {\em Ann. Statist.\/}~{\bf 33}, 2873--2903.

\bibitem[\protect\citeauthoryear{Yuan and Cai}{Yuan and Cai}{2010}]{Yuan2010}
Yuan, M. and Cai, T.~T. (2010).
\newblock A reproducing kernel {Hilbert} space approach to functional linear
  regression.
\newblock {\em Ann. Statist.\/}~{\bf 38}, 3412--3444.

\bibitem[\protect\citeauthoryear{Zhang}{Zhang}{2013}]{zhang2013}
Zhang, J.-T. (2013).
\newblock {\em Analysis of Variance for Functional Data}.
\newblock Chapman and Hall/CRC, Boca Raton.

\bibitem[\protect\citeauthoryear{Zhao, Zheng, and Leng}{Zhao, Zheng and
  Leng}{2026}]{zhao2023residual}
Zhao, J., Zheng, S. and Leng, C. (2026).
\newblock Residual importance weighted transfer learning for high-dimensional
  linear regression.
\newblock {\em J. Amer. Statist. Assoc.\/}, 1--14.

\end{thebibliography}
\end{document}